\documentclass[10pt]{article} 
\usepackage[preprint]{tmlr}

\usepackage{amsmath}
\usepackage{amssymb}
\usepackage{amsthm}

\usepackage{amsmath,amsfonts,bm}

\def\eqref#1{equation~\ref{#1}}

\def\1{\bm{1}}

\DeclareMathAlphabet{\mathsfit}{\encodingdefault}{\sfdefault}{m}{sl}
\SetMathAlphabet{\mathsfit}{bold}{\encodingdefault}{\sfdefault}{bx}{n}

\usepackage{booktabs}
\usepackage{graphicx}
\usepackage{algorithm}
\usepackage{algpseudocode}
\usepackage{hyperref}
\usepackage{url}
\usepackage{dsfont}

\newtheorem{definition}{Definition}
\newtheorem{proposition}{Proposition}

\newcommand{\Sp}{S}
\newcommand{\pLLM}{p_{\mathrm{LLM}}}
\newcommand{\ESS}{\mathrm{ESS}}
\newcommand{\Sdet}{S_{\mathrm{det}}}
\newcommand{\Sstoch}{S_{\mathrm{stoch}}}
\newcommand{\MAP}{\mathrm{MAP}}

\title{Interpretable Specifications for Sequential Refinement of LLM Output}

\author{\name Samuel Chege Maina \email smaina@strathmore.edu \\
      \addr Microsoft Research Africa\\
      \AND
      \name Felermino D. M. A. Ali \email t-fali@microsoft.com\\
      \addr Microsoft Research Africa\\
      \AND
      \name Elizabeth A. Ankrah \email t-ankrahliz@microsoft.com \\
      \addr Microsoft Research Africa\\
      }

\def\month{MM}  
\def\year{YYYY} 
\def\openreview{\url{https://openreview.net/forum?id=XXXX}} 

\begin{document}

\maketitle

\begin{abstract}
Cross-lingual deployment of large language models requires translating or adapting task instructions across languages, a process that induces instruction interpretation drift: the systematic loss of constraints, required elements, and prohibitions at the specification level even when surface-level semantic similarity remains high. Detecting drift is insufficient; what is needed is a mechanism to repair it. We introduce Specification-Guided Output Refinement (SGOR), which ensures cross-lingual outputs comply with source-language instructions by operating directly on generated text. SGOR represents each instruction as a structured specification encoding task type, constraints, required elements, prohibitions, output structure, and pragmatic requirements, capturing both explicit content directives and implicit organizational, audience, and culture-sensitive expectations. Given a target-language output, it extracts this specification, assesses compliance, computes structured gaps, and iteratively refines the output using Sequential Monte Carlo sampling over a causally ordered stage sequence; variance reduction techniques (Rao-Blackwellisation, adaptive tempering, compliance-gap-informed proposals, and systematic resampling) keep inference tractable under the severe particle budgets of LLM-based generation.

 We evaluate SGOR against three controlled baselines, each removing one design ingredient, across five languages and three generator models. On matched-item comparisons that hold the base output fixed, the full method attains the highest mean gain in instruction-following fidelity and the lowest variance, while a much simpler iterative baseline (DCI) remains competitive at roughly one-third of the cost. The advantage is not uniform: it concentrates in the hardest cases, namely low-quality initial outputs together with multi-hop and culturally grounded reasoning, and the achievable gain is governed more by an output's starting quality than by the choice of refinement strategy. These findings motivate a quality-gated routing policy that reserves the most expensive refinement for the inputs that benefit most.
\end{abstract}

\section{Introduction}\label{sec:intro}

Instruction-tuned large language models (LLMs) frequently satisfy the \emph{semantic intent} of a prompt while drifting from its \emph{operational requirements} \citep{zhou2023ifeval,jiang2024followbench,qin2024infobench}. A model asked to summarise a passage in exactly three bullet points, for example in Portuguese, without mentioning a competitor's name may produce an accurate summary that nonetheless uses four points, switches to English, or violates the prohibition outright. This gap between topical adequacy and full instruction compliance is well documented for monolingual English prompts, but it widens sharply in multilingual settings, where a single prompt simultaneously encodes task demands, structural requirements, and sometimes, culturally specific stylistic constraints whose difficulty varies with the model's competence in the target language \citep{brown2020,ouyang2022,conneau2020,ahuja2024}. Existing remedies have largely relied on holistic strategies: ask the model to "fix" its output, or iteratively identify and repair gaps \citep{madaan2023,saunders2022,paul2024}. Such one-step rewriting often corrects surface-level issues while neglecting interdependent requirements and, by committing to a single corrective trajectory, may produce outputs that are locally fluent but globally non-compliant.

We study Specification-Guided Output Refinement (SGOR), a post-generation repair framework. Instead of treating instruction following as an open-ended self-feedback loop in which the model is simply asked to fix its own output, SGOR frames it as a sequential inference problem: the output is corrected step-by-step, one requirement at a time, with each step refining an explicit estimate of how well the output complies with the prompt. SGOR decomposes each prompt into a six-component specification $S(p)=\langle T, C, R, F, O, P\rangle$: Task type, Constraints, Required elements, Forbidden elements, Output structure, and Pragmatic requirements. It then repairs the output one component at a time in a fixed causal order that applies destructive edits (such as removing forbidden content) before additive and holistic ones, reducing interference across edits. We instantiate SGOR as SGOR-SMC, which applies Sequential Monte Carlo (SMC) particle filtering: it maintains a population of $N=6$ diverse refinement paths through the specification space, then weights and resamples them by per-component compliance. 

To our knowledge, SGOR is the first to apply SMC to the post-hoc refinement of complete outputs, treating a finished generation rather than a partial token prefix as the random variable, which is what allows it to operate on black-box models. Where classical SMC \citep{gordon1993,doucet2001} tracks latent physical states under observational noise, we instead track an output’s instruction-compliance state through LLM-mediated corrections. Preserving particle diversity plays an analogous role, preventing collapse onto a single suboptimal correction path.


We evaluate SGOR against three controlled baselines, each of which removes exactly one of its design ingredients, so that the gap between SGOR-SMC and a given baseline measures the contribution of that ingredient alone. {ICA}
(iterative compliance alignment) keeps the ordered, component-by-component schedule but follows a single refinement path ($N=1$), isolating the value of particle diversity. {SCR} (specification-conditioned refinement) replaces
the staged schedule with one holistic rewrite conditioned on the full specification, isolating the joint value of decomposition and iteration. {DCI} (direct compliance injection) iterates holistically, repeatedly regenerating from the full list of detected gaps but without component-wise decomposition or a fixed order,  isolating the value of causal ordering. We run all four strategies over a common $(6{\times}5{\times}3)$ matrix: six tasks (summarization, creative writing, and four reasoning tasks: logical, multi-hop, causal, and cultural multi-hop), five languages (English, Swahili, German, Portuguese, and Arabic), and three generator models (GPT-4.1, Llama-3.3-70B, and GPT-5.5), yielding $4,532$ refined outputs.


On matched items that hold the base output fixed, the fairest like-for-like comparison, SGOR-SMC attains the strongest fidelity gains and the lowest variance, beating every baseline with significant effect sizes (for example $+0.059$ over the strong DCI baseline on shared generation IDs). This lead, however, is not uniform: it is concentrated in a few specific conditions rather than holding across the board. It pays off most where the refinement problem is hardest: low-quality initial outputs, multi-hop and cultural reasoning, and mid-resource Portuguese. In contrast, a simpler iterative baseline (DCI) is competitive on average at roughly one-third of the cost and outperforms SGOR-SMC on logical reasoning; the pooled means $(0.183$ versus $0.164)$ tell the same story descriptively but rest on unequal item sets, so we treat them as secondary to the matched-item contrasts. Improvements are more strongly associated with the quality of the starting output than with the choice of refinement strategy. These results motivate a quality-gated routing policy that reserves the expensive SGOR-SMC procedure for the inputs that benefit most, recovering the bulk of its gains at a fraction of the cost.

\textbf{Contributions.} This work makes three contributions, spanning a method, a controlled evaluation of it, and practical guidance from the results.
\begin{itemize}
\item \textbf{Framework.} We introduce SGOR, which casts instruction following as inference over an interpretable six-component specification $\langle T, C, R, F, O, P\rangle$, repairing an output one component at a time. Its particle-filtered instantiation SGOR-SMC is, to our knowledge, the first to bring Sequential Monte Carlo to LLM output repair, maintaining a population of refinement paths reweighted and resampled by per-component compliance.
\item \textbf{Evaluation.} We report a controlled, cross-lingual study over a $(6{\times}5{\times}3)$ matrix of tasks, languages, and generator models ($4{,}532$ refined outputs), in which every strategy repairs the same base outputs. Three baselines (ICA, SCR, and DCI) are exact ablations of SGOR-SMC: the SGOR-SMC$-$ICA and DCI$-$SCR contrasts each isolate a single ingredient (particle diversity and iteration respectively), while the SGOR-SMC$-$SCR gap bundles decomposition and iteration, so we attribute improvements to specific mechanisms where a contrast is single-ingredient and flag the joint contrasts as such.
\item \textbf{When it pays off.} Starting quality, not strategy choice, is the dominant predictor of gain, and SGOR-SMC's advantage concentrates in a few hard regimes. We propose a cost-optimised, quality-gated routing policy projected to recover most of its benefit at a fraction of the cost (prospective validation is left to future work), and report where simpler strategies match or beat it.
\end{itemize}

The remainder of the paper reviews related work, details the SGOR methodology, presents empirical results, and discusses trade-offs, limitations, and future directions.
\section{Related Work}\label{sec:related_work}

Four bodies of work bear on the problem of making a generated output comply with an
instruction that was written in another language. The first establishes that
instructions do not survive translation intact, and that adherence is best understood
not as a scalar but as a set of separately checkable requirements. The second, on
output refinement and automatic post-editing, has developed the machinery for
repairing a completed generation, but has consistently supplied that machinery with
unstructured or scalar feedback. The third, on Sequential Monte Carlo and test-time
compute, provides a mature inferential vocabulary for allocating a bounded budget
across a population of candidates, though it has so far been applied at decode time to
partial sequences. The fourth, on cultural adaptation and the reliability of
model-based evaluation, delimits what can currently be assessed automatically, and
therefore what any repair signal can be trusted to contain. We take each in turn and,
at the close, locate our own contribution against them.


\paragraph{Cross-lingual instruction following.} Multilingual models exhibit persistent
disparities across languages, scripts, and resource regimes
\citep{conneau2020,costajussa2022,muennighoff2022}, and multilingual evaluation suites
have extended benchmarking well beyond English \citep{zhao2023,ahuja2024}. Less well
characterised is what happens to an \emph{instruction} when it crosses a language
boundary. Multi-turn multilingual benchmarks report that constraint satisfaction
degrades markedly with distance from English and is worst for non-Latin scripts
\citep{he2024multiif}; models frequently respond in an unintended language even when
prompted correctly \citep{marchisio2024confusion}, a failure invisible to
semantic-similarity measures yet a hard violation of an explicit directive; and
semantically equivalent surface forms of the same instruction yield widely varying
compliance \citep{sclar2024,mizrahi2024}, which locates part of the difficulty in the
instruction's \emph{form} rather than in translation quality alone. Taken together,
these results indicate that a faithful translation is not a sufficient condition for a
faithfully followed instruction. What the literature does not supply is a
representation of an instruction that is stable under translation: adherence continues
to be measured against the instruction as a string, so the degradation is observed in
aggregate without being attributed to the particular requirement that was lost.

\paragraph{Instruction-following evaluation.} A line of verifiable benchmarks responds
to precisely that attribution problem by decomposing adherence into discrete,
individually checkable units. IFEval restricts attention to instructions whose
satisfaction can be verified programmatically \citep{zhou2023ifeval}, InFoBench
assesses compliance at the level of decomposed requirements \citep{qin2024infobench},
and FollowBench organises constraints into a hierarchical, multi-level structure of
increasing difficulty \citep{jiang2024followbench}. Two commitments of this literature
are load-bearing for any work that builds on it. First, an instruction admits a
faithful decomposition into a finite set of requirements, so that compliance is a
profile rather than a scalar. Second, a non-trivial subset of those requirements is
decidable without recourse to a model, by programmatic verification. The literature
stops, however, at measurement: the decomposition is constructed in order to produce a
score, and the resulting profile is consumed by a leaderboard rather than fed back to
the system that produced the output.


\paragraph{Refinement and self-correction.} Methods for guiding an output toward
desired properties have developed through three broad phases. The earliest intervened
during decoding, steering the token distribution toward target attributes within a
single generation pass \citep{dathathri2020}. As models grew capable enough to assess
their own work, attention shifted to post-hoc self-correction, in which a model
inspects a completed output and revises it
\citep{madaan2023,saunders2022,paul2024,bai2022}. These approaches differ mainly in the
source of the corrective signal: Self-Refine revises an output using the model's own
free-text critique; Reflexion accumulates verbal feedback across repeated attempts;
Self-Debug draws its corrections from execution traces \citep{chen2024}; and others
forgo prompting entirely, training a dedicated model to emit corrective edits
\citep{welleck2023,schick2022peer,raheja2023coedit}. Despite these differences the
methods share a common property, namely that the corrective signal is unstructured.
A free-form critique may flag that an output is deficient, yet it does not identify
which requirement was violated, leaving the model to infer both the fault and its
remedy. The consequences are now reasonably well established. Controlled studies find
that intrinsic self-correction, with no external signal to anchor it, frequently leaves
a model's reasoning untouched and at times actively degrades it
\citep{huang2024selfcorrect}, and a broader survey reaches the same conclusion, that
reliable self-correction generally requires an external signal rather than
introspection alone \citep{kamoi2024}. This is the negative result that makes the
decompositional benchmarks of the preceding paragraph consequential beyond
measurement: they are a candidate source of exactly the external, requirement-level
signal whose absence this literature identifies as the binding constraint.

\paragraph{Automatic post-editing and translation refinement.} Repairing a generated
output against a source-side requirement is the defining problem of automatic
post-editing (APE), in which a second system corrects the output of a first
\citep{chatterjee2018ape}, typically guided by reference-free quality estimation
\citep{rei2020comet}. LLMs have revived this line, with recent work using a strong
model to post-edit machine translation \citep{raunak2023ape} or to iteratively
translate, estimate, and refine \citep{chen2023itref,feng2025tear}. This is the closest
existing analogue to repairing a cross-lingual output post hoc, and it is instructive
chiefly in what it holds invariant. The quantity preserved is the \emph{semantics} of a
source sentence, and the quantity optimised is a scalar adequacy or quality estimate.
Such an estimate is by design insensitive to the class of violations at issue here: a
breached prohibition, a dropped required element, or a lost register may leave
adequacy essentially unchanged, since the post-edited text remains a faithful rendering
of its source. The APE formulation thus transfers the \emph{setting} of cross-lingual
post-hoc repair while leaving the \emph{objective} unsuited to instruction compliance.


\paragraph{Sequential Monte Carlo for language models.} A recent and fast-growing line
of work reframes constrained or controlled generation as probabilistic inference:
rather than treating decoding as a single greedy or sampled pass, it maintains a
population of candidate continuations and uses particle methods to steer that
population toward a target distribution. \citet{lew2023smc} cast the target as a
posterior specified by a probabilistic program and use SMC to steer generation toward
it; \citet{zhao2024twisted} introduce learned twist functions that sharpen the
intermediate potentials and yield more accurate posterior inference; \citet{loula2025}
enforce syntactic and semantic constraints on the fly by resampling against grammars
and validators during decoding; and \citet{puri2025} apply particle-based Monte Carlo
methods to test-time scaling, resampling candidate reasoning trajectories against a
reward model. A single structural choice unifies these approaches and determines their
scope of application. In each case the particle is a \emph{partial} object, a token
prefix or an incomplete reasoning trajectory, reweighted and resampled against
incremental potentials as the sequence is extended. This is a direct instantiation of
the classical particle filter, the sequential importance-resampling scheme first
formalised as the bootstrap filter by \citet{gordon1993} and established as a general
methodological framework by \citet{doucet2001}, transposed from state-space estimation
to autoregressive decoding. Two consequences follow from that choice. Because the
potentials are evaluated as the text is produced, the methods require access to the
decoding loop and are therefore unavailable for closed systems; and because a particle
is a prefix, the quantity being inferred is a continuation rather than a revision of a
finished text. The literature consequently leaves open whether the same inferential
discipline can be applied when the random variable is a complete object and the
sequence index is something other than token position.

\paragraph{Sequential Monte Carlo methodology.} Independently of its use in language
modelling, the SMC literature supplies a standard toolkit for the two difficulties that
arise whenever a population of weighted samples is advanced through a sequence of
targets: how to choose the intermediate targets, and how to prevent the weights from
degenerating. For the first, SMC samplers define a bridging sequence of distributions
that interpolates between a tractable initial target and the distribution of interest
\citep{neal2001,delmoral2006}, with the interpolating temperatures selected adaptively,
typically by solving at each step for the increment that holds a chosen degeneracy
criterion at a target level \citep{jasra2011,zhou2016}. For the second, the effective
sample size of \citet{kong1994} is the standard diagnostic of weight degeneracy and the
conventional trigger for resampling, and among resampling schemes systematic resampling
is preferred to multinomial resampling on established variance grounds
\citep{douc2005}. A third, complementary device is Rao--Blackwellisation
\citep{doucet2000rbpf}: where a component of the target can be evaluated in closed form,
marginalising it analytically and sampling only the remainder reduces estimator variance
at no cost in bias. These results are stated for kernels that are reversible or admit
tractable densities, a condition that no LLM-based mutation satisfies. The toolkit is
therefore available to work outside that regime only as a source of design principles
and as a guide to where variance is incurred, not as a guarantee of convergence to a
stated posterior.

\paragraph{Test-time reasoning, search, and selection.} A substantial body of research
demonstrates that allocating additional computation at inference time can serve as a
partial substitute for increased model scale, through chain-of-thought prompting
\citep{wei2022}, self-consistency sampling \citep{wang2023}, tree-structured
deliberation \citep{yao2023}, and systematic analyses of the optimal scaling of
test-time compute \citep{snell2024}. A complementary strand reranks a pool of candidate
generations with a learned scoring function, as in best-of-$N$ and verifier-guided
selection \citep{cobbe2021}, with process-level verifiers scoring intermediate steps
rather than only final answers \citep{lightman2024}. This literature contributes the
accounting convention on which any comparison of refinement strategies depends, namely
that methods differing in cost must be compared per unit of compute rather than in
absolute quality. Its interventions, however, are concentrated at the generation and
selection stages: candidates are drawn independently and then chosen among. How a fixed
budget is best spent on the \emph{refinement} of an existing output, where candidates
are not independent but descend from a common ancestor, is not addressed.

\paragraph{Constrained and controllable generation.} Lexically and logically constrained
decoding enforces target requirements during the generation process itself
\citep{dathathri2020,lu2022neurologic}. The guarantees are strong where they apply, but
they are bought with two restrictions. Such methods presuppose access to the model's
internal states or decoding procedure, which excludes the closed systems that dominate
deployment; and the constraint language is oriented toward hard, surface-level
properties, chiefly the presence or absence of lexical items and satisfiability over
them. Requirements of a softer kind, concerning the organisation of an output or its
appropriateness to an audience, are not expressible in that language and are
consequently absent from what constrained decoding is able to enforce.


\paragraph{Cultural and pragmatic adaptation.} A class of requirements is neither
lexical nor structural: audience, register, tone, and culture-specific convention.
Cross-cultural NLP has argued that such requirements are systematically under-served by
models and benchmarks built around English-language norms \citep{hershcovich2022}, and a
recent wave of benchmarks probes cultural knowledge and alignment directly
\citep{chiu2025culturalbench,myung2024blend}. Two findings from this literature
constrain any system that attempts to act on such requirements rather than merely score
them. Cultural appropriateness is weakly correlated with the surface features that
automatic metrics capture, and it resists reliable automatic evaluation, so a signal
derived from it will be noisier than one derived from a structural or lexical check.
Pragmatic requirements are thus simultaneously the most consequential dimension for
cross-lingual deployment and the least reliably measurable.

\paragraph{Reliability of LLM-based evaluation.} Model-based evaluation is now standard
for properties that admit no programmatic check, and its limitations are correspondingly
well documented: susceptibility to noise, position and verbosity effects, and systematic
bias, especially where the evaluated property is interpretive
\citep{zheng2023judging,liu2023geval}. The multilingual case is sharper still. LLM
judges are substantially less reliable outside English and degrade with resource level
\citep{hada2024,doddapaneni2025}, which means that in a cross-lingual study any measured
difference between languages is confounded with judge quality by construction. This has
a methodological implication that extends beyond evaluation: where a model-based
assessment is used not only to report a score but to generate the signal that drives a
correction, its noise enters the system twice. Controlling that noise, rather than
simply acknowledging it, becomes a design requirement, and the SMC variance literature
cited above is one of the few places where principled instruments for doing so are
available.

\paragraph{Iterative refinement and agentic loops.} A substantial body of work casts
generation as an iterative feedback \emph{loop} in which a model repeatedly evaluates
its own output against some criterion and corrects it: Self-Refine alternates
self-feedback with revision \citep{madaan2023}, Reflexion converts verbal feedback into
a learning signal across attempts \citep{shinn2023}, and related schemes teach models to
self-debug or self-correct their generations \citep{chen2024,welleck2023}. The paradigm
has recently been popularised as ``loop engineering'', which organises agentic systems
into nested loops at different timescales: a fast autonomous loop driven by a
specification and a set of evaluations, wrapped by slower loops in which a human refines
the specification and real-world usage reshapes the goal \citep{ng2026loops}. The
prescription is architectural rather than formal. The inner loop is specified by its
components, a specification, an evaluator, and a revision step, but not by the
distribution it targets or the criterion under which it terminates, and the design
choices within it, including how finely the specification is decomposed, in what order
its elements are addressed, and how many candidate revisions are maintained, are offered
as engineering guidance rather than as hypotheses that have been separately tested.
Whether those ingredients contribute to the mean quality of a repair, to its variance,
or to neither, remains an empirical question that the loop literature poses but does not
answer.

\paragraph{Specification, prompting, and behavioural testing.} Adjacent literatures
supply the remaining framing. Work on prompt engineering and controllable generation
treats the prompt as the locus of control \citep{liu2023,gu2023}; behavioural testing of
NLP systems decomposes competence into targeted capability tests rather than a single
aggregate score \citep{ribeiro2020}; and foundation-model surveys identify reliability
and controllability as central open desiderata \citep{bommasani2021}. Methodologically,
the standard for attributing an improvement to a specific design element is the
controlled ablation, in which candidate components are removed one at a time from an
otherwise identical system \citep{lipton2019}, a discipline that the refinement
literature has applied unevenly, with new loops more often compared against weak
single-pass baselines than against reduced versions of themselves.


\paragraph{Positioning.} SGOR is assembled from the openings these literatures leave.
It takes from the verifiable-benchmark line the premise that an instruction decomposes
into separately checkable requirements, and uses that decomposition as a corrective
signal rather than as a score, which is the structured external signal the
self-correction literature identifies as missing. It adopts the setting of automatic
post-editing, post hoc repair of a target-language output against a source-side
requirement, while replacing the scalar adequacy objective with a requirement-level
compliance profile. It retains the inferential discipline of SMC for language models
but changes the random variable from a token prefix to a complete output, which is what
permits operation on closed systems, and it draws its variance-reduction design from the
SMC methodology above while claiming no posterior consistency, since LLM mutation
kernels meet none of that theory's conditions. Finally, it treats the ingredients of the
agentic inner loop as ablatable hypotheses rather than as prescriptions.
Table~\ref{tab:positioning} summarises this placement along four axes: the
representational level at which a method acts, whether it measures, selects, or repairs,
whether it acts on the prompt or the output, and whether it is designed for
cross-lingual use.

\begin{table}[t]
\centering
\small
\begin{tabular}{lllll}
\toprule
Approach & Level & Action & Target & Cross-lingual \\
\midrule
LLM-as-judge \citep{zheng2023judging}      & Surface       & Measure & Output & Limited \\
IFEval / FollowBench \citep{zhou2023ifeval,jiang2024followbench} & Structured & Measure & Output & No \\
Self-Refine / Reflexion \citep{madaan2023,shinn2023} & Surface & Refine & Output & No \\
Constitutional AI \citep{bai2022}          & Principles    & Refine  & Output & No \\
Best-of-$N$ / verifiers \citep{cobbe2021}  & Surface       & Select  & Output & No \\
Constrained decoding \citep{lu2022neurologic} & Token      & Constrain & Output & No \\
SMC steering \citep{lew2023smc,loula2025}  & Token         & Steer   & Output & No \\
Particle test-time scaling \citep{puri2025} & Trajectory   & Select  & Output & No \\
APE / MT refinement \citep{chatterjee2018ape,raunak2023ape} & Semantics & Refine & Output & Multilingual \\
\textbf{SGOR-SMC}                   & Specification & Refine  & Output & Multilingual \\
\bottomrule
\end{tabular}
\caption{Positioning of SGOR relative to representative prior approaches. ``Level'' is
the representation an approach acts on; ``Action'' is what it does with that
representation; ``Target'' is whether it operates on the prompt or the generated
output.}
\label{tab:positioning}
\end{table}

\section{Methodology}
\label{sec:method}

SGOR frames instruction-following as an approximate Bayesian inference problem over complete generated outputs. An instruction is mapped to an interpretable six-component specification, a candidate output is scored against it, and the resulting {compliance gap} drives a refinement process toward specification-compliant outputs. The target of~\eqref{eq:target} is a posterior, $\text{posterior}\propto \text{prior}\times\text{likelihood}$: the generator's distribution $\pLLM(o)$ is the prior, which keeps refined text fluent and on-topic, while the exponentiated compliance gap $\exp(-\lambda\,G(\Sp,o))$ is a soft likelihood that treats "the specification is satisfied" as evidence. A compliant output incurs no penalty, whereas each violation attenuates its posterior mass exponentially, so posterior draws are outputs that are both natural under the generator and faithful to the specification (\S\ref{sec:target-method}). The inference is {approximate}, because the normaliser is intractable and the output space cannot be enumerated. In contrast to decode-time particle methods that operate on partial token sequences, SGOR treats a {complete} output as the random variable, allowing post hoc refinement of black-box generations. SGOR-SMC, the principal variant of SGOR, approximates the target distribution using a six-stage Sequential Monte Carlo (SMC) sampler augmented with multiple variance-reduction mechanisms. This section formalises each stage; hyper-parameters and the evaluation protocol follow in \S\ref{sec:setup}.

\paragraph{The language models and their roles.} SGOR is model-agnostic and employs a large language model in four distinct functional roles: (i)~The generator produces the candidate output to be refined; its sampling distribution defines the prior $\pLLM(o)$ in~\eqref{eq:target}. To verify that the results are not tied to a particular model, we evaluate three different generators (\S\ref{sec:setup}). (ii)~The extractor implements $E$ in~\eqref{eq:extraction}, transforming the input instruction into a structured six-component specification. (iii)~The assessor evaluates an output against the specification to produce the compliance profile $A(o\mid\Sp)$. Some checks are delegated to deterministic verifiers, while the remainder are performed directly by the assessor. (iv)~The refiner applies a mutation kernel $\mathcal{R}_k$ that edits an output to close a specific compliance gap. The extractor, assessor, and refiner are realized as prompted instances of the same instruction-tuned backbone, while the generator is varied as an experimental factor. No component is fine-tuned; SGOR operates entirely at inference time.

\paragraph{A running example.}  To illustrate the pipeline concretely, we trace one instruction through every stage of the method:
\begin{quote}\itshape "Write a 150-word formal product announcement in German for enterprise customers. Use exactly three short paragraphs, do not mention pricing, and end with a clear call to action."
\end{quote}
We return to this example after each definition to show what the corresponding object looks like in practice.

\subsection{The six-component specification schema}
\label{sec:schema}

\begin{definition}[Specification]
\label{def:spec}
The extraction function $E:\mathcal{P}\to\mathcal{S}$ maps a source instruction $p$ to a six-component specification
\begin{equation}
E(p) = \Sp = \bigl\langle T(p),\,C(p),\,R(p),\,F(p),\,O(p),\,P(p)\bigr\rangle,
\label{eq:extraction}
\end{equation}
where $T\in\mathcal{T}$ is the (categorical) task type, $C$ a set of constraints, $R$ required elements, $F$ explicit prohibitions, $O$ output-structure requirements, and $P$ pragmatic requirements.
\end{definition}

The two final components distinguish SGOR from purely lexical instruction-following schemas. Whereas constraints $C$ specify \emph{what} measurable properties an output must have (length, language, format), output structure $O$ specifies the \emph{relational} arrangement of content: sequencing, hierarchy, flow, composition, framing, and proportional emphasis. Pragmatic requirements $P$ encode \emph{for whom} and \emph{in what communicative context} the output is produced: audience, register, cultural convention, tone, implicit expectations, and accessibility. Extraction is modelled as stochastic and run with $M$ independent samples per instruction to capture specification uncertainty.

For the running example, the extractor returns the specification shown in Table~\ref{tab:running_spec}, in which each list-valued component is expanded into a small set of atomic, individually checkable requirements rather than a single opaque instruction.

\begin{table}[h]
\centering
\begin{tabular}{@{}cll@{}}
\toprule
 & Component & Extracted requirement(s) \\
\midrule
$T$ & Task type             & \emph{product announcement} \\
$C$ & Constraints           & $\approx$150 words; language $=$ German; exactly three paragraphs \\
$R$ & Required elements      & contains a call to action \\
$F$ & Explicit prohibitions  & mentions pricing \\
$O$ & Output structure       & three short paragraphs; call-to-action placed last \\
$P$ & Pragmatic requirements & formal register; audience $=$ enterprise customers \\
\bottomrule
\end{tabular}
\caption{Six-component specification $\Sp$ extracted for the running example.
Each list-valued component decomposes into atomic, individually verifiable
requirements.}
\label{tab:running_spec}
\end{table}

The two open-ended components, $O$ and $P$, are the hardest to operationalise, so we give each an explicit sub-type taxonomy (Appendix~\ref{app:taxonomies}, Tables~\ref{tab:O_taxonomy} and~\ref{tab:P_taxonomy}). These taxonomies tell the extractor what kinds of requirement to look for and let the assessor route each requirement to an appropriate check.

Components also differ in how their compliance can be checked. Some properties are \emph{deterministically verifiable} without a model call (section and heading counts, list structure, paragraph count, contraction absence, Flesch--Kincaid grade), while others are \emph{stochastically assessable} and require the LLM assessor: argument ordering, logical flow, audience appropriateness, cultural fit. Crucially, the split runs \emph{within} $O$ and $P$, not just between components: "exactly three paragraphs" (deterministic) and "each paragraph builds on the previous" (stochastic) both belong to $O$. This verifiability split is exploited for variance reduction in \S\ref{sec:vr-method}.

\subsection{Compliance assessment and gap analysis}
\label{sec:gap-method}

\begin{definition}[Compliance profile and gap]
\label{def:profile}
Given an output $o$ and specification $\Sp$, the compliance profile is $A(o\mid\Sp)=\langle\alpha_T,\alpha_C,\alpha_R,\alpha_F,\alpha_O,\alpha_P\rangle$, where $\alpha_T\in\{0,1\}$ indicates task-type match and $\alpha_C,\alpha_R, \alpha_O,\alpha_P$ are the satisfied subsets of the corresponding components (and $\alpha_F$ the violated prohibitions). The compliance gap is $\Delta S=\langle\Delta T,\Delta C,\Delta R,\Delta F,\Delta O,\Delta P\rangle$ with $\Delta C = C\setminus\alpha_C$ and analogously for the other set-valued
components.
\end{definition}

Assessment combines deterministic and model-based evaluation. Deterministically verifiable requirements are checked using exact functions \(v_i:\mathcal{O}\to\{0,1\}\), including regexes, counters, readability metrics, and language identification. For requirements in \(O\) and \(P\) that require judgment, the assessor follows a fixed protocol. Structure (\(O\)) is assessed by first extracting an organisational representation \(\Omega(o)\) (e.g., section boundaries, heading hierarchy, paragraph order, and list structure) and then matching \(\Omega(o)\) against each \(o_i\in O\). Pragmatics (\(P\)) is evaluated through targeted yes/no probes for each requirement, such as whether the output is appropriate for the specified audience or maintains the required register. Since pragmatic assessments are inherently more interpretive, the assessor receives culture-aware guidance, and the most subjective categories (\(P_{\mathrm{cult}}\) and \(P_{\mathrm{impl}}\)) are marked as lower reliability.


For the running example, suppose the generated draft is 220 words long, slips one English sentence into otherwise German text, uses four paragraphs, states a monthly price, and does end with a call to action. The profile then records $\alpha_T=1$ (it is an announcement), the German-language and word-count and paragraph-count constraints as unsatisfied, the prohibition on pricing as \emph{violated}, the "three paragraphs" and "CTA-last" structure requirements as partly unmet, and the formal-register pragmatic requirement as satisfied.

The gap collapses to a scalar \emph{severity score}
\begin{equation}
G(\Sp,o) = w_T \mathds{1}_{[\Delta T\neq 0]} 
+ w_C\frac{|\Delta C|}{|C|} + w_R\frac{|\Delta R|}{|R|} + w_F\frac{|\Delta F|}{|F|} + w_O\frac{|\Delta O|}{|O|} + w_P\frac{|\Delta P|}{|P|},
\label{eq:severity}
\end{equation}
with weights $w_k\ge 0$, $\sum_k w_k = 1$ (empty component sets contribute zero). Each set-valued term measures the \emph{fraction} of that component's requirements left unmet, so a component with one violation out of three contributes $1/3$ of its weight. The weights $w_k$ encode editorial priorities (Table~\ref{tab:weights}), and the default values used in our experiments are restated in \S\ref{sec:setup}. From the gap we define the compliance score $\phi(o)=1-G(\Sp,o)$, and we report \emph{improvement} as the increase in $\phi$ from the original output to the refined one. Crucially, the structured gap $\Delta S$ is not only used to compute this score but is also the representation on which the refinement kernels condition, so assessment and repair operate on a single shared object.

\begin{table}[t]
\centering
\small
\begin{tabular}{cll}
\toprule
Component & Weight & Rationale \\
\midrule
$w_T$ (task type)        & 0.25 & Fundamental correctness of the response genre \\
$w_C$ (constraints)      & 0.20 & Measurable structural compliance \\
$w_R$ (required elements)& 0.15 & Content completeness \\
$w_F$ (prohibitions)     & 0.15 & Hard exclusions \\
$w_O$ (output structure) & 0.10 & Organisational fidelity \\
$w_P$ (pragmatic)        & 0.15 & Communicative fitness \\
\bottomrule
\end{tabular}
\caption{Default severity weights and their rationale. Weights sum to one; task realisation carries the most mass and hard exclusions the least.}
\label{tab:weights}
\end{table}

\subsection{Probabilistic formulation and the cost of joint enforcement}
\label{sec:target-method}

\begin{definition}[SGOR target distribution]
\label{def:target}
Given $\Sp$ and a generator with distribution $\pLLM(\cdot)$, the target is
\begin{equation}
\pi(o\mid\Sp) = \frac{1}{Z}\,\pLLM(o)\,\exp\!\bigl(-\lambda\,G(\Sp,o)\bigr),
\qquad
G(\Sp,o)=\!\!\sum_{j\in\{F,C,O,R,P,T\}}\!\! G_j(o),
\label{eq:target}
\end{equation}
where $\lambda>0$ controls enforcement strength and $Z$ is the normaliser.
\end{definition}

Intuitively, \eqref{eq:target} tilts the generator's distribution toward compliance: the prior $\pLLM(o)$ keeps text fluent and on-topic, while $\exp(-\lambda\,G(\Sp,o))$ rewards adherence, leaving a fully compliant output ($G=0$) unchanged and penalising each violation, with $\lambda$ setting how sharply. The normaliser $Z$ is intractable, so we approximate $\pi$ by sampling rather than evaluating it directly.

The natural approach is importance sampling: we draw outputs from the generator ($q=\pLLM$) and reweight them by $w_n=\exp(-\lambda\,G(\Sp,o_n))$, estimating expectations by the self-normalised average $\hat I_{\mathrm{IS}}=\sum_n W_n f(o_n)$, $W_n=w_n/\sum_m w_m$. Its reliability is governed by the effective sample size $\ESS=(\sum_n W_n^2)^{-1}$, which collapses when a few draws dominate the weight. Enforcing many components at once makes $\pi$ sharply peaked and monotonically degrades $\ESS$ (Appendix~\ref{app:ess}, Proposition~\ref{prop:ess}), so single-shot enforcement is unstable at the small particle budgets ($N=5$--$20$) typical of LLM refinement, which is why a staged sampler is required.

\subsection{Sequential Monte Carlo refinement}
\label{sec:smc-method}

SGOR-SMC bridges the prior $\pLLM$ to the fully-constrained target through a sequence of $K=6$ intermediate targets, one per component:
\begin{equation}
\pi_k(o)\propto\pLLM(o)\prod_{j=1}^{k}\exp\!\bigl(-\lambda_j\,G_j(\Sp,o)\bigr),
\qquad k=1,\dots,6.
\label{eq:intermediate}
\end{equation}
Here each $\lambda_j>0$ is the enforcement strength of component $j$, and the target~\eqref{eq:target} is the special case $\lambda_j\equiv\lambda$, so that $\pi_6\propto\pi$. In practice the sampler does not fix the $\lambda_j$ in advance but reaches each successive $\pi_k$ by adaptive tempering, selecting a per-stage coefficient $\beta_k$ that keeps the effective sample size healthy (Algorithm~\ref{alg:smc}).
The components are introduced in the causal order
\begin{equation}
\underbrace{F}_{k=1}\to\underbrace{C}_{k=2}\to\underbrace{O}_{k=3}
\to\underbrace{R}_{k=4}\to\underbrace{P}_{k=5}\to\underbrace{T}_{k=6}.
\label{eq:ordering}
\end{equation}
The ordering is causal: prohibitions first, since deleting forbidden content can invalidate later repairs; then constraints, which fix the feasible shell of length and format; structure before required elements, so content enters an already-stable organisation; pragmatics fifth, as register and tone are surface adjustments to a content-complete draft; and task type last, being a holistic property of the finished output. Algorithm~\ref{alg:smc} gives the sampler.

\begin{algorithm}[t]
\caption{SMC-Guided Output Refinement ($K=6$)}
\label{alg:smc}
\begin{algorithmic}[1]
\Require Output $o$, specification $\Sp$, particles $N$, stages $K=6$
\State Partition $\Sp$ into $\Sdet$ and $\Sstoch$ \Comment{Rao-Blackwellisation}
\State Initialise $\{o_n^{(0)}\}_{n=1}^{N}\gets$ generate $N$ variants of $o$
\State Compute initial weights $w_n^{(0)}\propto\exp(-\beta_0\,G(\Sp,o_n^{(0)}))$
\For{$k=1,\dots,6$}
    \State Choose $\beta_k$ as the largest value s.t.\ $\ESS_k\ge N/2$ \Comment{Adaptive tempering}
    \State Reweight $\tilde w_n^{(k)}=w_n^{(k-1)}\exp(-\beta_k\,G_k(\Sp,o_n^{(k-1)}))$ and normalise to $W_n^{(k)}$
    \State $\ESS_k = 1/\sum_n (W_n^{(k)})^2$
    \If{$\ESS_k < N/2$}
        \State Systematic resample; reset $W_n^{(k)}\gets 1/N$
    \EndIf
    \For{each particle $n$}
        \State Assess component-$k$ gap $\Delta S_k$ of $o_n^{(k-1)}$
        \State Refine $o_n^{(k)}\gets\mathcal{R}_k(o_n^{(k-1)},\Delta S_k)$ \Comment{Gap-informed mutation}
        \State Update $\phi_{\mathrm{det}}$ exactly and $\phi_{\mathrm{stoch}}$ via the LLM assessor
    \EndFor
\EndFor
\State \Return $o^{*}=\arg\max_n \phi(o_n^{(6)})$ \Comment{$\MAP$ estimate}
\end{algorithmic}
\end{algorithm}

A by-product of the sampler is an unbiased estimate of the normalising constant,
\begin{equation}
\hat Z_K = \prod_{k=1}^{6}\frac{1}{N}\sum_{n=1}^{N}\tilde w_n^{(k)},
\label{eq:normaliser}
\end{equation}
whose per-stage factors $\hat Z_k$ form a six-dimensional \emph{difficulty profile}: a small $\hat Z_3$ flags hard structural reorganisation, a small $\hat Z_5$ flags
hard pragmatic adaptation.

\paragraph{Initialisation, mutation, and selection.} The sampler is initialised with $N$ diverse variants of the input draft (Algorithm~\ref{alg:smc}, line~2). Each stage kernel $\mathcal{R}_k$ is a \emph{constrained}, content-preserving rewrite that conditions on the stage-$k$ gap $\Delta S_k$ and leaves already-satisfied components untouched, with specialised prompts for structure ($k=3$) and pragmatics ($k=5$). Because the deliverable is a single output rather than a distribution, the algorithm returns the highest-scoring particle (the maximum \emph{a posteriori}, or MAP, estimate). Appendix~\ref{app:kernels} gives the kernel prompt templates and a stage-by-stage trace of the running example.

\subsection{Variance reduction}
\label{sec:vr-method}

The six-stage sampler is intrinsically noisy, owing to a vast discrete output space, stochastic LLM-based scoring, and tiny particle budgets; the noise is also unequal across components, with pragmatic and structural judgements the most ambiguous ($\sigma_{\mathrm{prag}}^2\ge\sigma_{\mathrm{struc}}^2\ge\sigma_{\mathrm{judge}}^2$). SGOR-SMC therefore layers six complementary techniques. Three are standard for SMC: Rao-Blackwellisation of deterministically checkable components, adaptive tempering that maintains $\ESS\ge N/2$, and systematic resampling. Three target the noise diagnosed above: gap-informed content-preserving proposals confine each rewrite to the current gap, while multi-judge consensus and hierarchical structure scoring directly attenuate the two largest terms, $\sigma_{\mathrm{prag}}^2$ and $\sigma_{\mathrm{struc}}^2$. Our ablations indicate that this machinery acts chiefly by reducing variance rather than raising the mean (Table~\ref{tab:variance}). Appendix~\ref{app:vr} gives the full treatment, including the variance bounds and the pragmatic-anchor mechanism (Tables~\ref{tab:vr} and~\ref{tab:anchors}).

\subsection{Refinement strategies and baselines}
\label{sec:strategies-method}

All four strategies share the same extraction, assessment, and gap front-end and differ only in the kernel $\mathcal{R}$, which makes the baselines \emph{exact ablations} of SGOR-SMC. \textbf{SCR} performs one holistic rewrite conditioned on the full specification and gap. \textbf{DCI} also rewrites holistically, regenerating from the rendered multi-component gap and iterating until gains stall, but without decomposition or particles. \textbf{ICA} walks the causal order $\{F,C,O,R,P,T\}$ one component at a time, re-assessing after each step, i.e.\ SGOR-SMC's schedule collapsed to a single particle ($N=1$). SGOR-SMC adds particle diversity ($N$ particles with resampling) on top of ICA's ordered decomposition. The contrasts thus isolate distinct ingredients: SGOR-SMC$-$SCR isolates decomposition$+$iteration, SGOR-SMC$-$ICA isolates particle diversity, and SGOR-SMC$-$DCI isolates causal ordering, an attribution we exploit throughout section \S\ref{sec:results}.

On the running example the strategies diverge in both cost and robustness. SCR ($\sim$3 calls) issues one rewrite for everything at once, and may delete the price yet also drop a paragraph and reintroduce an English phrase. DCI ($\sim$8--16 calls) regenerates from the full gap list and re-checks until gains stall, with each pass free to perturb earlier fixes. ICA ($\sim$12 calls) walks $F\!\to\!C\!\to\!O\!\to\!R\!\to\!P\!\to\!T$ once with a single draft, so an unlucky stage-3 restructuring has no sibling to fall back on. SGOR-SMC ($\sim$36 calls $=N{\times}K$) runs the same schedule over $N$ particles with resampling, so the stage-3 reorganisation that best preserves the CTA survives and is carried forward. The progression from SCR to SGOR-SMC therefore adds, in order, decomposition, iteration, and particle diversity, at rising cost.

\section{Experimental Setup}\label{sec:setup}

\paragraph{Evaluation matrix.} We evaluate refinement over a $6\times5\times3$ matrix: six tasks (\emph{summarization}, \emph{creative\_writing}, \emph{logical\_reasoning}, \emph{multihop\_reasoning}, \emph{causal\_reasoning}, \emph{cultural\_multihop\_reasoning}), five languages (English \texttt{eng\_Latn}, Swahili \texttt{swa\_Latn}, German \texttt{deu\_Latn}, Portuguese \texttt{por\_Latn}, Arabic \texttt{arb\_Arab}), and three generator models (\texttt{gpt-4.1}, \texttt{llama-3.3-70B}, \texttt{gpt-5.5}), all served through Azure OpenAI. English is the control condition; the language panel deliberately mixes high-resource (German), mid-resource (Portuguese), low-resource (Swahili), and morphologically rich RTL, non-Latin (Arabic) settings. Each strategy is run per task--language cell, giving 30 cells and four strategies per cell; the released results comprise 117 cell files and 4{,}532 refined outputs.

\paragraph{Stimuli and base generations.} Source passages are aligned multilingual Wikipedia excerpts available in all five languages, yielding 30 parallel examples per language. Each passage is paired with task prompts and issued to the three generators, producing the base outputs to be refined (2{,}636 generations after filtering). This isolates refinement as the independent variable: every strategy repairs the \emph{same} base outputs, so improvements reflect the refinement procedure rather than generation differences.

\paragraph{Specification extraction and fidelity scoring.} For every output we extract the six-component specification $S = \langle T,C,R,F,O,P\rangle$ with a closed-schema LLM prompt that normalises all components to English regardless of input language (extractor temperature $0.1$). Fidelity is the gap between the target specification (extracted from the prompt) and the output specification. Component deltas use an indicator for task type $T$ and semantic Jaccard for the list-valued components, matching items by \texttt{text-embedding-ada-002} cosine similarity at a $0.80$ threshold so paraphrases count as matches. The aggregate score is a weighted sum (defaults: $T=0.25$, $C=0.20$, $R=0.15$, $F=0.15$, $O=0.10$, $P=0.15$); we report sensitivity under uniform, content-heavy, and structure-heavy weightings. \emph{Improvement} is refined minus original aggregate fidelity. This aggregate is an \emph{automated proxy} for instruction-following fidelity, and we treat it as such throughout the results rather than as a validated human judgement. It is not, however, wholly estimated: the task-type indicator $T$ (weight $0.25$) is computed by exact match and needs no judge, and further deterministically verifiable requirements in $C$, $F$, and $O$ (counts, regexes, readability, language identification) are scored exactly, so a substantial share of the aggregate is exact rather than LLM-estimated. That the deterministic and semantic-Jaccard components move together on the list-valued dimensions is internal-consistency evidence that the proxy is not arbitrary; a stratified human study (\S\ref{sec:limitations}) remains the definitive validation.

\paragraph{Refinement strategies.} SGOR-SMC uses $N=6$ particles, systematic resampling when ESS$/N<0.5$, refinement temperature $0.7$, and early exit when aggregate fidelity reaches $0.95$ (components already $\geq0.9$ are skipped). The three baselines are exact ablations: ICA is the same ordered pass with $N=1$; SCR is one holistic rewrite; DCI iterates gap-targeted rewrites (up to four, stopping on a $<0.005$ gain). Approximate cost is $\sim$36, $\sim$12, $\sim$3, and $\sim$8--16 LLM calls per output, respectively, enabling improvement-per-call comparisons. We fix the particle count at $N=6$ rather than tuning it: this is a deliberately small budget at the low end of the $N=5$--$20$ range typical of LLM refinement, chosen to match the six specification stages so that the flagship cost is a clean $N{\times}K\approx36$ calls and stays in the same compute band as the baselines. We therefore treat $N$ as fixed throughout and leave a systematic sweep of the particle count to future work.

\paragraph{Statistical analysis.} We report 10{,}000-sample bootstrap confidence intervals, one-sample $t$-tests against zero, paired matched-item tests on shared generation IDs, and Cohen's $d$ effect sizes. Refinement decoding uses temperature $0.7$; extraction uses $0.1$; sampling for partial sweeps is seeded ($42$) for reproducibility.

\paragraph{Model roles and reproducibility.} The pipeline uses four LLM roles: a \emph{generator} that produces the base output, an \emph{extractor} that maps the source instruction to the six-component specification, an \emph{assessor} that scores per-component compliance (the LLM-as-judge), and a \emph{refiner} that rewrites the output. Within each task--language cell the extractor, assessor, and refiner are drawn from the same model family as the generator, so no single fixed judge is shared across generators. Table~\ref{tab:repro} records the exact settings; all values are taken from the released configuration and no result depends on a hyper-parameter that is not listed here. Each model is invoked through a pinned Azure OpenAI deployment snapshot recorded in that configuration, so the specific model versions are fixed rather than tracking a rolling alias, and the verbatim role prompts (extractor, assessor, and the stage kernels) are reproduced in Appendix~\ref{app:kernels}.

\begin{table}[t]
\centering
\small
\begin{tabular}{lll}
\toprule
Role / setting & Where it applies & Value \\
\midrule
Generators & Base outputs & \texttt{gpt-4.1}, \texttt{llama-3.3-70B}, \texttt{gpt-5.5} \\
Extractors & Specification extraction & Extractor matches the generator per cell \\
Assessors & Compliance / gap scoring & Same model family as the generator per cell \\
Refiner & Component rewriting & Same model family as the generator per cell \\
Extraction temperature & Closed-schema spec extraction & 0.1 \\
Refinement temperature & Component rewriting & 0.7 \\
Particles $N$ & SMC population size & 6 \\
Resample threshold & ESS fraction triggering resampling & 0.5 (i.e.\ $N/2$) \\
Convergence threshold & Early-stop aggregate fidelity & 0.95 \\
Semantic match & Embedding, threshold for Jaccard & \texttt{text-embedding-ada-002}, cosine 0.80 \\
Default weights & $T,C,R,F,O,P$ & 0.25, 0.20, 0.15, 0.15, 0.10, 0.15 \\
Seed & Partial sweeps & 42 \\
Model snapshots & Azure OpenAI serving & Pinned deployment snapshots in the released config \\
Prompt templates & Extractor, assessor, kernels & Reproduced verbatim in Appendix~\ref{app:kernels} \\
\bottomrule
\end{tabular}
\caption{Reproducibility block: the model roles, decoding temperatures, and SMC hyper-parameters used in all experiments.}
\label{tab:repro}
\end{table}

\section{Results}\label{sec:results}

Our analysis draws on the refined outputs described above, which populate a fully crossed experimental grid defined by four refinement strategies, six tasks, and five languages, which together yield $120$ distinct
strategy--task--language combinations, or \emph{cells}; within each cell, the design further varies the three generator models and the parallel source passages, so that a single cell aggregates many individual outputs. The dataset therefore offers near-complete coverage of the design space (a limitation we revisit in \S\ref{sec:limitations}). 

We address several questions in turn:
\begin{enumerate}
\item[(i)] which strategy improves fidelity most \emph{on average} and how reliably (\S\ref{sec:overall});
\item[(ii)]  how much of the outcome is determined by the input itself rather than the strategy (\S\ref{sec:ceiling});
\item[(iii)]  how gains vary across languages (\S\ref{sec:lang}), tasks (\S\ref{sec:task}) and the six specification components (\S\ref{sec:comp});
\item[(iv)]  what the gains cost (\S\ref{sec:cost}).
\end{enumerate}

Throughout, \emph{improvement} is the change in weighted aggregate fidelity, and $*$, $**$, $***$ denote $p<0.05$, $0.01$, $0.001$ under two-sided one-sample $t$-tests against zero. Because these significance markers are computed independently across many task, language, and component cells, we treat the per-cell stars as \emph{exploratory}: they are not corrected for multiple comparisons, and therefore individual cell-level markers should be read as descriptive flags rather than confirmatory family-wise-controlled tests, and the substantive conclusions rest on the aggregate and matched-item effects rather than on any single starred cell. To keep comparisons fair across strategies that converge early or skip cells, we report both pooled means and paired matched-item contrasts on shared generation IDs.

\subsection{Overall strategy comparison}
\label{sec:overall}
Our primary comparison is the paired matched-item contrast on shared generation IDs (Table~\ref{tab:pairs}), the fairest like-for-like test as it holds the base output fixed and is therefore robust to the unequal cell coverage and differing starting-quality distributions that confound pooled averages. On matched items SGOR-SMC beats every baseline with significant effect sizes: $+0.151$ over the single-pass SCR ($d=1.05$), $+0.101$ over ICA ($d=0.86$), and $+0.059$ over the strong DCI baseline ($d=0.42$), all $p<0.001$ (\S\ref{sec:cost} localises these gaps by component). It is also the most \emph{reliable} strategy, with the lowest coefficient of variation ($\mathrm{CV}=1.23$) of any method, so on a like-for-like basis it is simultaneously the strongest and the most stable refiner. This combination matters because many deployment settings are governed by worst-case rather than expected behaviour, where a method that occasionally fails badly is unacceptable even if its average is high. A strategy that is simultaneously the best in expectation and the most stable in dispersion is therefore the most attractive choice precisely in the regimes where reliability, not just mean performance, is the binding constraint.

\begin{figure}[t]
\centering
\includegraphics[width=0.6\linewidth]{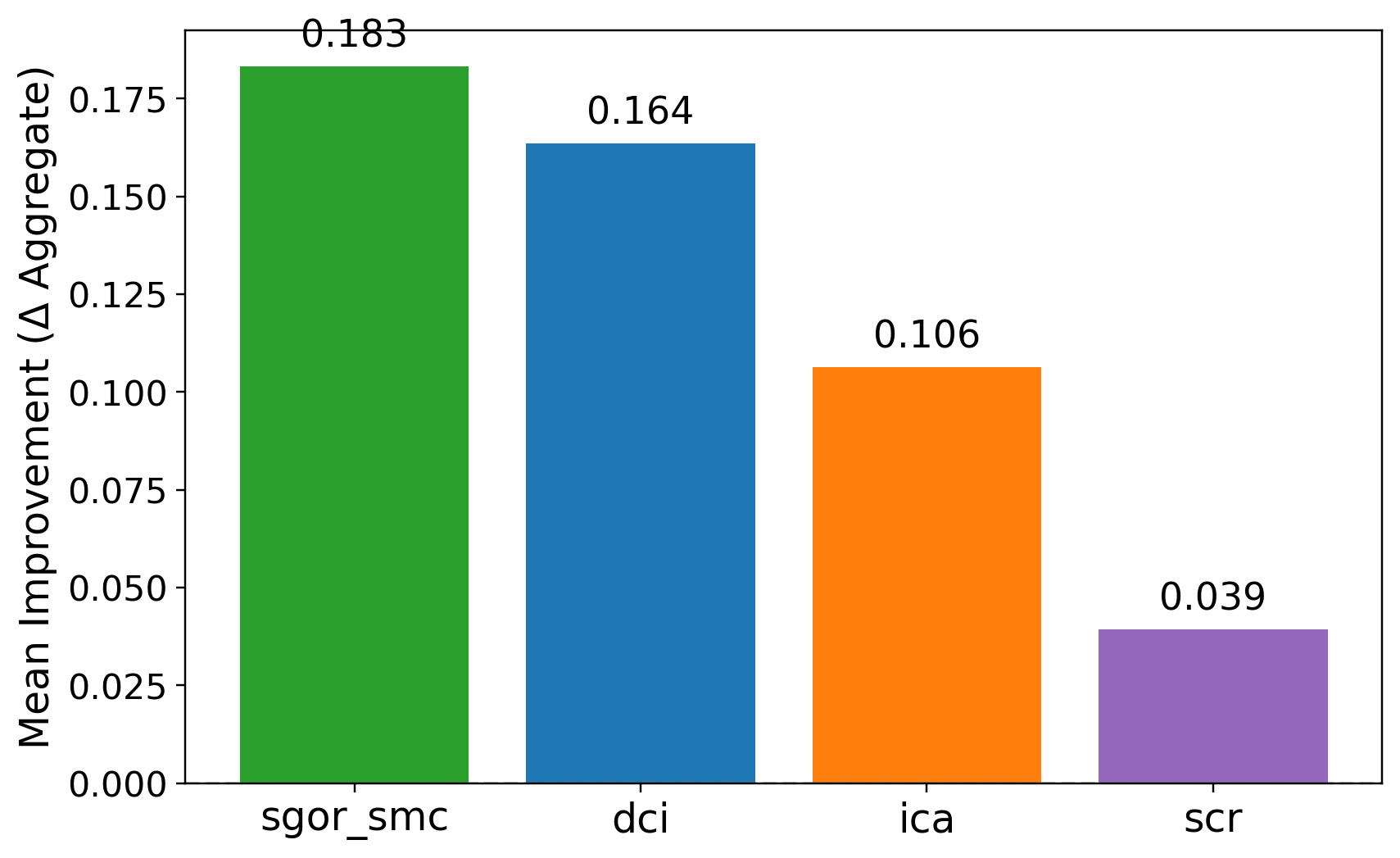}
\caption{Mean improvement by strategy with 95\% bootstrap confidence intervals. All four strategies are significantly positive; error bars reflect bootstrap uncertainty.}
\label{fig:strategy}
\end{figure}

As descriptive support, the pooled means over all observations reproduce the same ranking, SGOR-SMC $>$ DCI $>$ ICA $>$ SCR, with each strategy significantly positive (Table~\ref{tab:overall}, Fig.~\ref{fig:strategy}); SGOR-SMC raises weighted aggregate fidelity from $0.455$ to $0.638$, an absolute gain of $0.183$ ($95\%$ bootstrap CI $[0.164,0.203]$, $d=0.82$). We treat these pooled figures as secondary and descriptive because they aggregate strategies over unequal item sets and starting-quality distributions; the matched-item contrasts above are the comparison we rely on for the headline claim.

The baseline ordering is itself informative, because the baselines are constructed so that certain adjacent contrasts isolate a single ingredient while others bundle two, and reading the differences with that structure in mind attributes value to specific design choices. Read in this way, Table~\ref{tab:overall} functions as a ladder of ablations, though not every rung is single-ingredient. We consider these contributions in turn. First, particle diversity accounts for an improvement of $+0.077$ (SGOR-SMC over ICA), a clean single-ingredient contrast that isolates the effect of maintaining multiple correction paths rather than one, since ICA is SGOR-SMC's ordered decomposition collapsed to $N=1$. Second, iteration contributes $+0.125$ (DCI over SCR), likewise a single-ingredient contrast that captures the value of repeated rather than single-pass revision, since both are holistic. Third, the $+0.067$ gap from SCR to ICA is \emph{not} a pure decomposition effect: ICA differs from the single holistic rewrite SCR by both decomposing the specification into components \emph{and} walking them under the staged causal schedule, so this contrast bundles decomposition with the ordered schedule and should be read as their joint effect rather than charged to decomposition alone. No single choice dominates; rather, the full method accumulates its advantage from the combination, and only the two single-ingredient contrasts (SGOR-SMC$-$ICA and DCI$-$SCR) attribute a gain to one mechanism outright.

The pattern in the variance of these improvements is equally informative (Table~\ref{tab:variance}). Removing particles while retaining decomposition (ICA) nearly doubles the coefficient of variation, from $1.23$ to $2.19$, and the single-pass rewrite (SCR) is more unstable still, at $\mathrm{CV}=4.85$. This progression reframes particle filtering as, in the first instance, a \emph{variance-reduction} mechanism. Maintaining $N=6$ diverse correction paths substantially raises the probability that at least one particle discovers an effective edit, so that the benefit of the method manifests as much in improved consistency as in a higher mean.

The instability of single-path refinement is most clearly exposed when the results are disaggregated by language (Table~\ref{tab:lang}). The performance of ICA varies sharply across languages, ranging from a strong $0.215$ in Portuguese and $0.146$ in English down to a near-zero $0.021$ in German and $0.010$ in Swahili. With only a
single correction path available, component-wise refinement effectively becomes a \emph{lottery}, in that its outcome depends on whether the one sampled trajectory happens to be productive. SGOR-SMC, by contrast, maintains $N=6$ particles per cell and thereby renders a productive path far more likely in any given setting. These observations constitute the clearest evidence that the operative value of particle filtering lies in predictability rather than in a uniform increase in the mean.

\begin{table}[ht!]
\centering
\begin{tabular}{lrrrrrrr}
\toprule
Strategy & $n$ & Orig. & Refined & Mean $\Delta$ & $d$ & Calls & $\Delta$/call \\
\midrule
SGOR-SMC (ours) & 511  & 0.455 & 0.638 & 0.183*** & 0.82 & 36 & 0.0051 \\
DCI             & 1480 & 0.405 & 0.569 & 0.164*** & 0.73 & 12 & 0.0136 \\
ICA             & 1104 & 0.438 & 0.545 & 0.106*** & 0.46 & 12 & 0.0089 \\
SCR             & 1437 & 0.427 & 0.466 & 0.039*** & 0.21 & 3  & 0.0131 \\
\bottomrule
\end{tabular}
\caption{Overall improvement by strategy. Orig./Refined are mean aggregate fidelity before/after; $d$ is Cohen's $d$ against zero; Calls is the approximate LLM-call budget per output; $\Delta$/call is mean improvement per call.}
\label{tab:overall}
\end{table}

\begin{table}[ht!]
\centering
\begin{tabular}{lccccr}
\toprule
Strategy & Particles & Decomp. & Iterative & Mean $\Delta$ & CV \\
\midrule
SGOR-SMC (ours) & $N=6$ & \checkmark & \checkmark & 0.183 & 1.23 \\
DCI             &  -      & holistic   & \checkmark & 0.164 & 1.37 \\
ICA             & $N=1$ & \checkmark & \checkmark & 0.106 & 2.19 \\
SCR             &  -      & holistic   & single     & 0.039 & 4.85 \\
\bottomrule
\end{tabular}
\caption{Reliability and ablation view. Each baseline removes one SGOR-SMC ingredient; CV is the coefficient of variation (std/mean, lower is more reliable).}
\label{tab:variance}
\end{table}

The headline caveat is that DCI, which employs neither particle filtering nor component decomposition, attains $89.6\%$ of SGOR-SMC's mean gain ($0.164$ versus $0.183$) at roughly one-third of the cost (its $\sim$8--16 calls, midpoint $\sim$12, against SGOR-SMC's $\sim$36) and wins $15$ of $29$ directly comparable cells. We read this not as a weakness of SGOR-SMC but as a precise empirical boundary:
the additional machinery justifies its cost only in specific regimes, which the remaining subsections identify.

\subsection{Starting quality dominates strategy choice}\label{sec:ceiling}

The single strongest predictor of improvement is not the strategy but the \emph{starting quality} of the output. Improvement correlates strongly and negatively with original aggregate fidelity for every strategy ($r$ between
$-0.60$ and $-0.71$), so roughly 40--50\% of the variance in outcomes is fixed before any refinement is applied. Stratifying by quality quartile makes the consequences concrete (Table~\ref{tab:quartile}). In the bottom quartile,
SGOR-SMC improves fidelity by $0.441$ ($0.096$ above DCI and $0.076$ above ICA), but in the top quartile all strategies converge toward zero, and SCR (and ICA) actively \emph{degrade} already-good outputs (SCR: $-0.060$ in Q4).

\begin{table}[t]
\centering
\begin{tabular}{lrrrr}
\toprule
Quartile & SGOR-SMC & DCI & ICA & SCR \\
\midrule
Q1 (lowest)  & 0.441 & 0.345 & 0.365 & 0.200 \\
Q2           & 0.223 & 0.152 & 0.109 & 0.037 \\
Q3           & 0.070 & 0.047 & 0.010 & $-$0.021 \\
Q4 (highest) & 0.064 & 0.045 & $-$0.023 & $-$0.060 \\
\bottomrule
\end{tabular}
\caption{Mean improvement by starting-quality quartile (Q1 = lowest original fidelity). Negative values indicate degradation. SGOR-SMC's advantage is concentrated in low-quality inputs; only SGOR-SMC and DCI stay non-negative
everywhere.}
\label{tab:quartile}
\end{table}

Two practical conclusions follow. First, the highest-leverage decision in a refinement pipeline is \emph{whether to refine at all}, not which strategy to use: spending compute on outputs that already score well yields negligible returns and, for SCR/ICA, real risk of regression. Second, only SGOR-SMC and DCI are "safe" without a pre-screening gate, because they remain non-negative across all quartiles. We return to the routing implications in \S\ref{sec:routing}.

\subsection{Cross-lingual analysis}
\label{sec:lang}

\begin{figure}[t]
\centering
\includegraphics[width=0.7\linewidth]{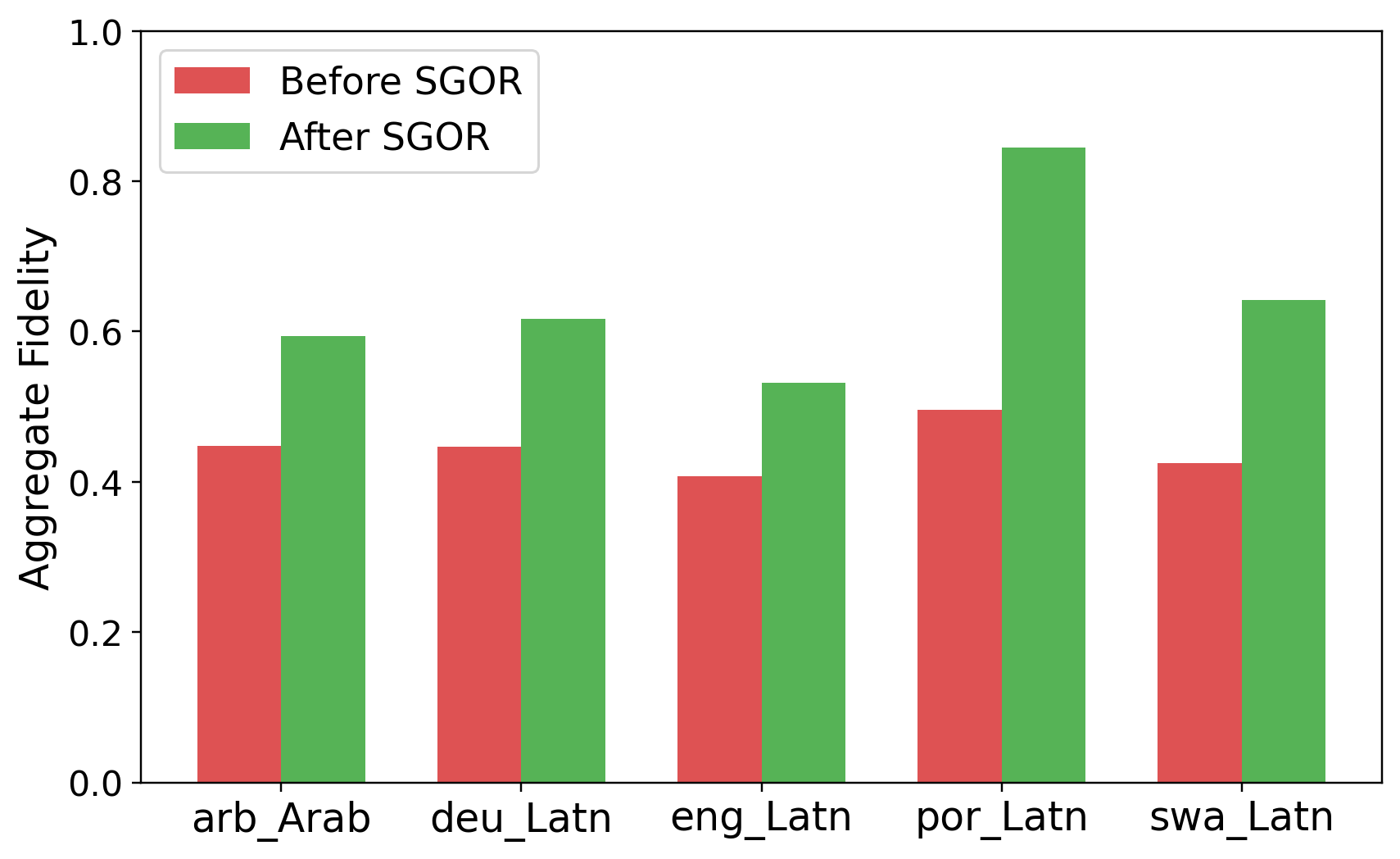}
\caption{Per-language before/after aggregate fidelity for SGOR-SMC, showing the Portuguese peak and the depressed Arabic ceiling.}
\label{fig:lang}
\end{figure}

Cross-lingual behaviour is heterogeneous rather than uniform (Table~\ref{tab:lang}, Fig.~\ref{fig:lang}). SGOR-SMC peaks dramatically in Portuguese (0.349, nearly double its all-language mean) and is the strongest observed strategy in Swahili (0.218) and Arabic (0.146); DCI leads in English (0.170) and German (0.214), the two high-resource Latin-script languages. Aggregating by resource level sharpens the pattern (Table~\ref{tab:resource}): DCI wins the high-resource group (0.187 vs 0.143) while SGOR-SMC wins the low/mid-resource group decisively (0.237 vs 0.166). The interpretation is that when the base model is strong, its first correction is usually adequate and the $N=6$ particles converge on the same fix, making diversity redundant; when the base model is weaker, diverse exploration is what discovers a viable correction.

Portuguese is the clearest "Goldilocks" case. The model is competent enough to generate meaningful corrections when several paths are explored, yet not so competent that a single pass reliably locates the optimum. This \textit{intermediate} regime is precisely where particle filtering yields the greatest benefit, as evidenced by the largest single-cell margin in the study: cultural multihop reasoning in Portuguese, at $+0.320$ over DCI. 

Arabic illustrates the opposite pressure. Every strategy underperforms in Arabic relative to the Latin scripts, achieving only some $50--65\%$ of the improvement observed there. Crucially, this penalty is consistent \emph{across} all four strategies, which indicates that it originates in the base model's limited competence on right-to-left, non-Latin, morphologically rich text rather than in any particular refinement method. SGOR-SMC still records the highest absolute gain in Arabic, partially offsetting the deficit through exploration, but the binding constraint lies upstream in the generator itself. A more subtle observation is that SGOR-SMC's \emph{relative} advantage also contracts in this setting: its margin over DCI falls from a ratio of $1.56$, averaged across the Latin scripts, to $1.34$ in Arabic. Particle diversity is of least value when the base model is too weak to convert any of the explored paths into a correct edit. This bounds the mid-resource "sweet spot" identified for Portuguese (\S\ref{sec:lang}) from below: exploration becomes worthwhile only once base competence is high enough to render some correction paths viable, and Arabic falls just short of that threshold.

Matched-item contrasts computed on shared generation identifiers reinforce this picture on a language-by-language basis. SGOR-SMC surpasses ICA by $+0.121$ on Swahili, which constitutes the single clearest case in favour of particle filtering, and in Arabic it exceeds SCR by $+0.153$ and DCI by $+0.063$. Taken together, these results indicate that ordered, component-wise repair becomes most valuable precisely in the settings where lexical, structural, and right-to-left formatting constraints interact.

\begin{table}[t]
\centering
\begin{tabular}{lrrrr}
\toprule
Language & SGOR-SMC & ICA & SCR & DCI \\
\midrule
English (eng\_Latn)    & 0.124*  & 0.146*** & 0.064*** & 0.170*** \\
Swahili (swa\_Latn)    & 0.218** & 0.010    & 0.027*   & 0.177*** \\
German (deu\_Latn)     & 0.170   & 0.021    & 0.065*** & 0.214*** \\
Portuguese (por\_Latn) & 0.349***& 0.215*** & 0.021    & 0.211*** \\
Arabic (arb\_Arab)     & 0.146***& 0.069*** & 0.020**  & 0.109*** \\
\bottomrule
\end{tabular}
\caption{Mean improvement by language and strategy. Significance is against zero; $n$ varies by cell coverage (e.g.\ Portuguese SGOR-SMC $n=90$, German $n=10$).}
\label{tab:lang}
\end{table}

\begin{table}[t]
\centering
\begin{tabular}{lrrl}
\toprule
Group & SGOR-SMC & DCI & Winner \\
\midrule
High-resource (eng, deu)        & 0.143 & 0.187 & DCI \\
Low/mid-resource (por, swa, arb)& 0.237 & 0.166 & SGOR-SMC \\
\bottomrule
\end{tabular}
\caption{Mean improvement by resource group. SGOR-SMC wins where base-model competence is lower; DCI wins in high-resource languages.}
\label{tab:resource}
\end{table}

\subsection{Task-level analysis}\label{sec:task}

\begin{figure}[t]
\centering
\includegraphics[width=0.7\linewidth]{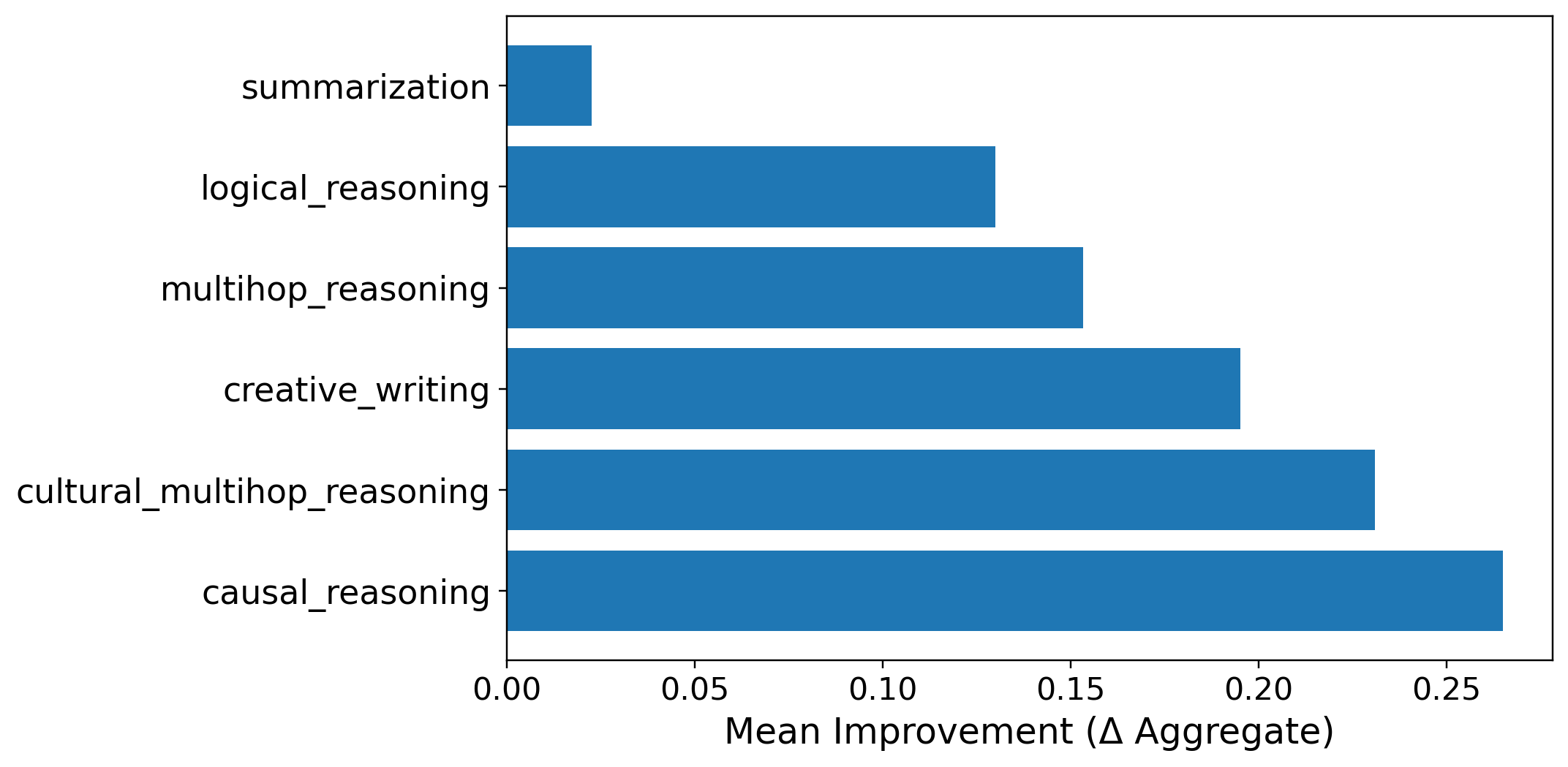}
\caption{Task-wise comparison across strategies, highlighting large reasoning-task gains and the logical-reasoning exception.}
\label{fig:task}
\end{figure}

Task complexity governs both the magnitude of the benefit from refinement and the identity of the winning strategy (Table~\ref{tab:task}, Fig.~\ref{fig:task}). The gains are largest for causal reasoning (0.265) and cultural multihop reasoning (0.231), tasks whose outputs must jointly satisfy factual, structural, and pragmatic requirements, and smallest for summarization (0.023), where little remains to repair. SGOR-SMC is most consistently dominant on the multi-hop tasks, winning 4 of 5 languages in cultural multihop reasoning and achieving large
multihop margins (Swahili $+0.238$, English $+0.226$). This pattern accords with the SMC intuition that diverse particles explore alternative ways of linking reasoning steps while resampling concentrates effort on the paths that succeed.

The notable exception is logical reasoning, where the holistic DCI baseline outperforms SGOR-SMC in \emph{every language shown} (Table~\ref{tab:logical}; the four languages for which a logical-reasoning cell is available), by margins ranging from $+0.076$ (English) to $+0.267$ (German). A natural interpretation is that logical coherence is a \emph{global} property of an argument. Decomposing the specification into six independently repaired components fragments a chain of reasoning that ought to be edited as a whole, whereas the "diagnose the whole output, then fix" loop of DCI preserves it. This finding provides direct evidence
that component-wise refinement is not universally appropriate, and it helps explain why DCI remains so competitive overall. Creative writing is a revealing intermediate case. Although DCI edges out the pooled mean ($0.201$ vs $0.195$), the \emph{matched-item} advantage of SGOR-SMC over ICA reaches its maximum here ($+0.161$). This result is consistent with the intuition that particle diversity is most beneficial when many locally plausible but globally inconsistent continuations compete, a setting in which a single repair path is liable to commit to a poor one.

\begin{table}[t]
\centering
\begin{tabular}{lrrrr}
\toprule
Task & SGOR-SMC & ICA & SCR & DCI \\
\midrule
Summarization               & 0.023*** & 0.007*   & 0.004    & 0.025*** \\
Creative writing            & 0.195*** & 0.168*** & 0.153*** & 0.201*** \\
Logical reasoning           & 0.130*** & 0.131*** & 0.028    & 0.224*** \\
Multihop reasoning          & 0.153*** & 0.102*** & 0.039*** & 0.151*** \\
Causal reasoning            & 0.265*** & 0.155*** & 0.031    & 0.251*** \\
Cultural multihop reasoning & 0.231*** & 0.137*** & 0.028    & 0.180*** \\
\bottomrule
\end{tabular}
\caption{Mean improvement by task and strategy. SGOR-SMC leads on reasoning-heavy tasks; DCI wins logical reasoning; gains are small for all strategies on
summarization.}
\label{tab:task}
\end{table}

\begin{table}[t]
\centering
\begin{tabular}{lrrr}
\toprule
Language & DCI & SGOR-SMC & DCI advantage \\
\midrule
German     & 0.300 & 0.033 & $+$0.267 \\
Swahili    & 0.223 & 0.009 & $+$0.214 \\
Portuguese & 0.396 & 0.301 & $+$0.095 \\
English    & 0.212 & 0.135 & $+$0.076 \\
\bottomrule
\end{tabular}
\caption{Logical reasoning: DCI dominates SGOR-SMC in every language shown (the four languages with a logical-reasoning cell; Arabic is not shown), suggesting coherence degrades under component decomposition.}
\label{tab:logical}
\end{table}

\subsection{Component-level analysis}
\label{sec:comp}

\begin{figure}[t]
\centering
\includegraphics[width=0.55\linewidth]{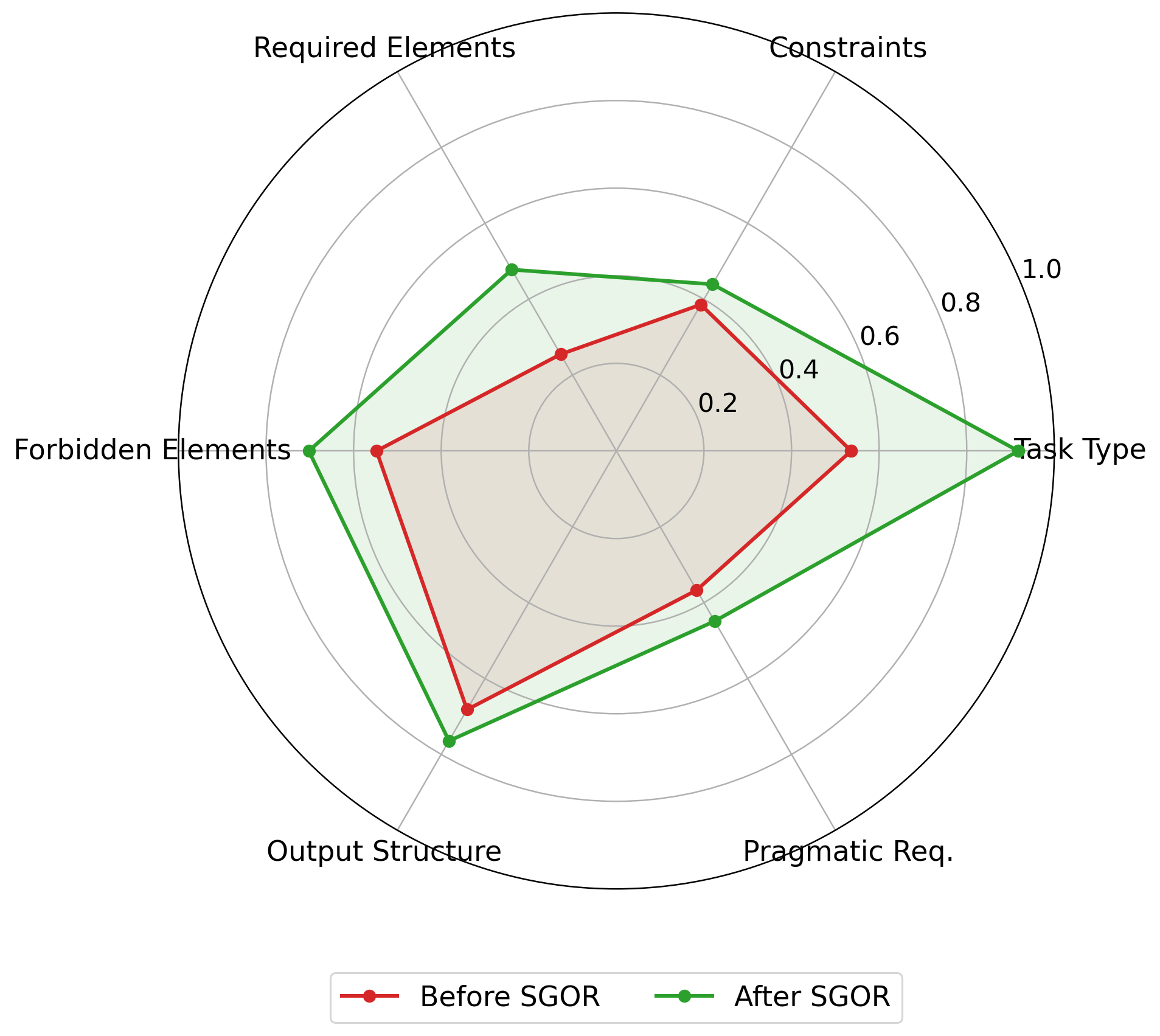}
\caption{Per-component before/after radar plot for SGOR-SMC across the six
specification dimensions, showing the large task-type recovery.}
\label{fig:radar}
\end{figure}

\begin{figure}[t]
\centering
\includegraphics[width=1\linewidth]{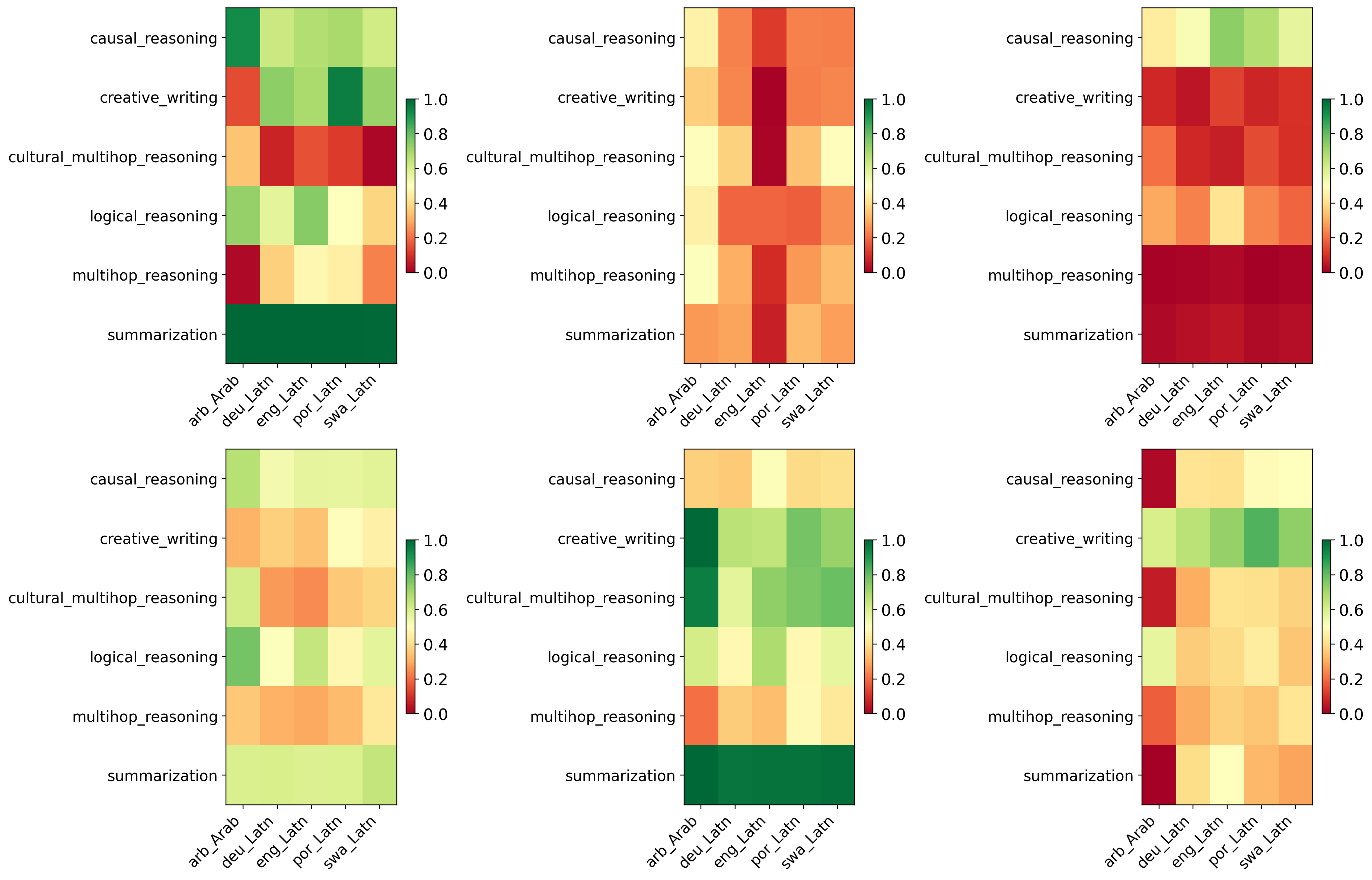}
\caption{Baseline component-drift heatmap across tasks and languages: darker cells
mark dimensions where unrefined outputs diverge most from the target
specification, motivating targeted repair.}
\label{fig:drift}
\end{figure}

Decomposing SGOR-SMC's gains by specification component (Table~\ref{tab:comp}, Figs.~\ref{fig:radar} and~\ref{fig:drift}) reveals a striking and somewhat counter-intuitive pattern. The largest improvement is in
task type ($T$, $+0.382$, raising compliance from 0.536 to 0.918), followed by required elements ($R$, $+0.223$) and forbidden elements ($F$, $+0.155$); constraints ($C$) is the hardest to repair ($+0.054$). What is surprising is the
relationship to the causal refinement order $F\!\to\!C\!\to\!O\!\to\!R\!\to\!P\!\to\!T$: if early, destructive edits cascaded into later gains, the earliest components should improve most. Instead $T$, refined \emph{last}, gains the most, while $C$, refined second, gains least (Table~\ref{tab:comp} lists components by gain and annotates their order position).

The most parsimonious explanation is that $T$ (a single categorical task-type judgement) is an "easy" framing fix that any late holistic pass can secure, whereas $C$ encodes heterogeneous, often mutually constraining rules that resist
repair regardless of when they are addressed. This qualifies, rather than refutes, the cascade rationale: ordering still reduces interference (as the SGOR-over-DCI margin shows), but the dominant driver of component gains is
intrinsic component difficulty, not position in the sequence. Whether a reversed, $T$-first ordering would do better is an open question we flag for future work.

\begin{table}[t]
\centering
\begin{tabular}{llcrrrr}
\toprule
& Component & Order & Before & After & Gain & $d$ \\
\midrule
T & Task type           & 6 (last) & 0.536 & 0.918 & 0.382*** & 0.79 \\
R & Required elements   & 4        & 0.255 & 0.478 & 0.223*** & 0.45 \\
F & Forbidden elements  & 1 (first)& 0.548 & 0.702 & 0.155*** & 0.48 \\
O & Output structure    & 3        & 0.682 & 0.765 & 0.083*** & 0.18 \\
P & Pragmatic req.      & 5        & 0.367 & 0.449 & 0.082*** & 0.18 \\
C & Constraints         & 2        & 0.386 & 0.439 & 0.054*** & 0.23 \\
\bottomrule
\end{tabular}
\caption{SGOR-SMC component gains ($n=511$), ordered by gain. "Order" is the position of the component in the causal refinement sequence $F\!\to\!C\!\to\!O\!\to\!R\!\to\!P\!\to\!T$; note that the last-refined component
($T$) gains most and the second ($C$) gains least.}
\label{tab:comp}
\end{table}

\subsection{Cost, convergence, and pairwise tests}
\label{sec:cost}

We now detail the paired matched-item tests introduced as our primary comparison in
\S\ref{sec:overall} (Table~\ref{tab:pairs}), which hold the base output fixed on
shared generation IDs and so are not confounded by the differing cell coverage that
affects pooled means. On matched items
SGOR-SMC beats ICA by $+0.101$ ($d=0.86$), SCR by $+0.151$ ($d=1.05$), and DCI
by $+0.059$ ($d=0.42$), all $p<0.001$. The ordering of effect sizes is itself a
mechanistic decomposition: the largest gap is over the single-pass SCR (isolating
the combined value of decomposition and iteration), the next over ICA (isolating
particle diversity), and the smallest, but still significant, over DCI
(isolating causal ordering on top of iteration). In other words, decomposition and
iteration contribute most, particle diversity adds a second layer of robustness,
and causal ordering supplies a smaller additional stability gain. Localising
these gaps by component shows they are not diffuse: the SGOR-over-ICA advantage
concentrates in task type, required elements, and forbidden elements (precisely
the dimensions where an unlucky single repair path blocks later recovery), while
the SGOR-over-SCR advantage instead loads onto task type, required elements, and
pragmatic requirements, consistent with holistic one-shot rewrites trading
pragmatic nuance for surface-level fixes.

\begin{figure}[t]
\centering
\includegraphics[width=0.6\linewidth]{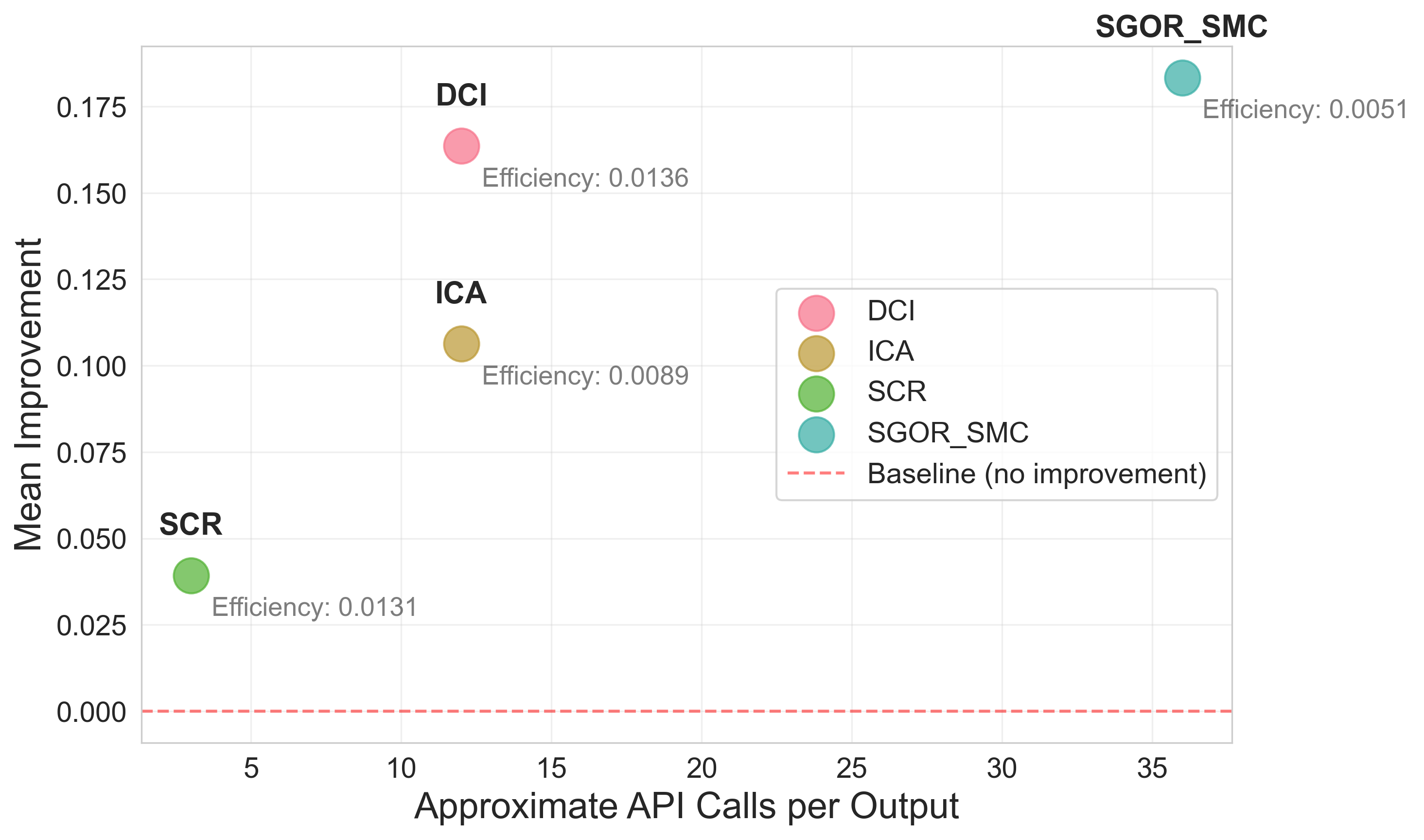}
\caption{Cost--benefit frontier: absolute improvement against approximate API
calls per output. SGOR-SMC sits at the high-fidelity, high-cost corner.}
\label{fig:cost}
\end{figure}

\begin{figure}[t]
\centering
\includegraphics[width=0.6\linewidth]{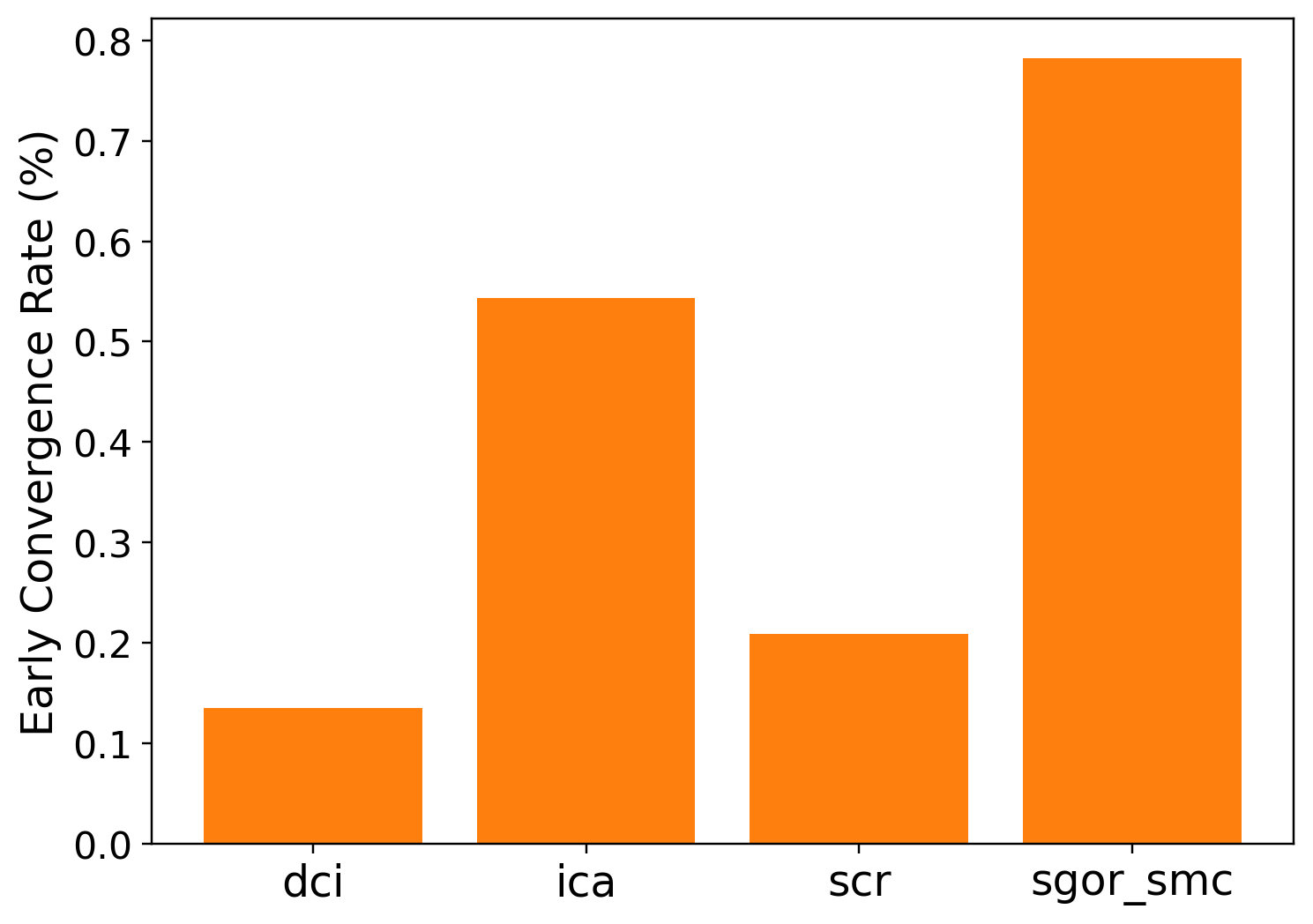}
\caption{Early-convergence rates across strategies; many SGOR-SMC runs exit before
exhausting the full particle$\times$component budget.}
\label{fig:conv}
\end{figure}

\begin{figure}[t]
\centering
\includegraphics[width=1\linewidth]{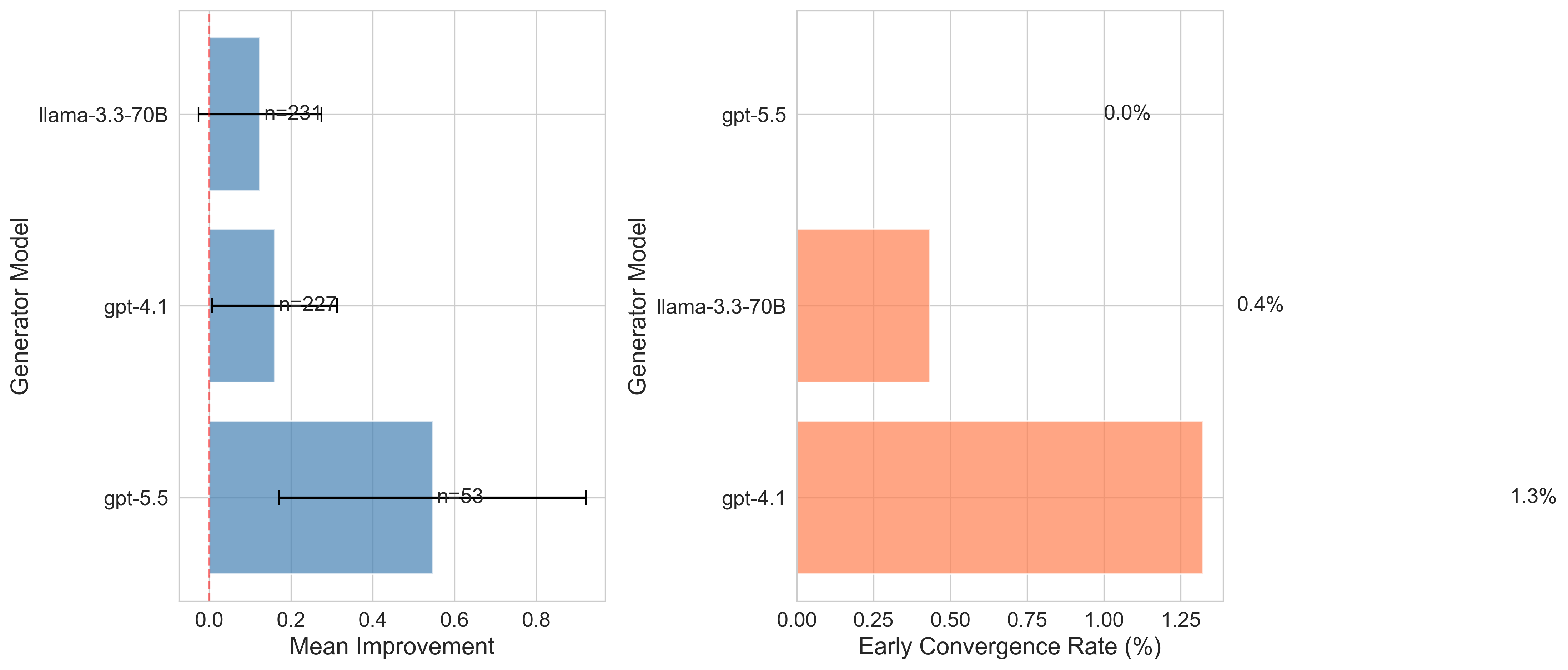}
\caption{SGOR-SMC improvement across the three generator models, indicating the
ranking is not driven by a single model.}
\label{fig:model}
\end{figure}

\begin{figure}[t]
\centering
\includegraphics[width=1\linewidth]{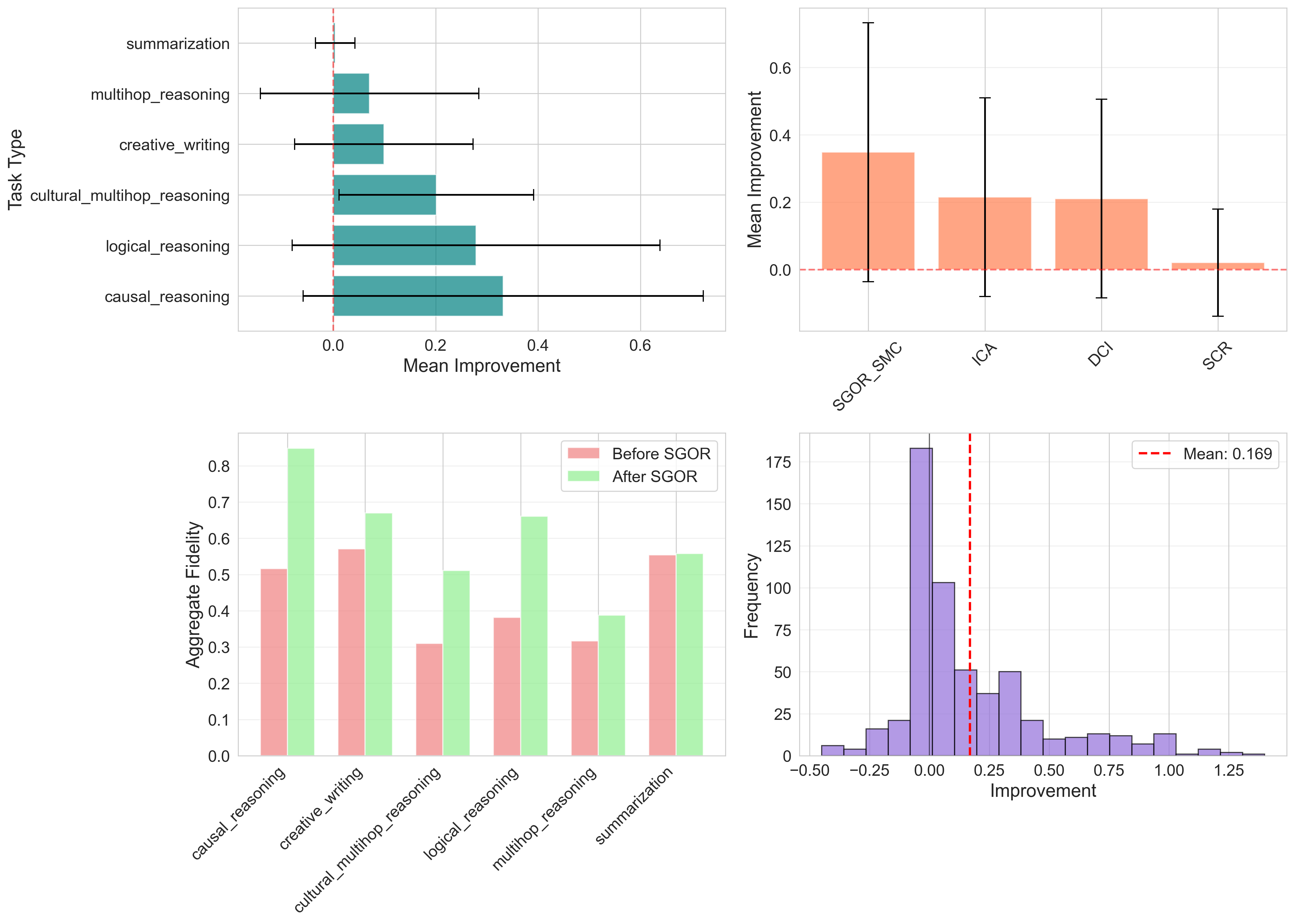}
\caption{Portuguese (\texttt{por\_Latn}) spotlight: the regime where SGOR-SMC's
advantage over all baselines is largest.}
\label{fig:spotlight}
\end{figure}

These quality advantages must be read against cost. SGOR-SMC's $\sim$36 calls buy
maximum fidelity but the worst gain-per-call ($0.0051$); SCR ($\sim$3) and DCI
($\sim$8--16) are 2--3$\times$ more call-efficient
(Fig.~\ref{fig:cost}). Inverting the ratio makes the premium concrete in
deployment terms: buying one-tenth of a point of aggregate fidelity costs roughly
$19.6$ SGOR-SMC calls, against $11.3$ for ICA, $7.6$ for SCR, and $7.3$ for DCI
(midpoint cost estimates). Convergence behaviour (Fig.~\ref{fig:conv}) shows that many
SGOR-SMC runs exit early once components clear the $0.9$ threshold, which tempers
the nominal worst case. The model comparison (Fig.~\ref{fig:model}) indicates the
strategy ranking is not an artefact of a single generator, and the Portuguese
spotlight (Fig.~\ref{fig:spotlight}) drills into the most favourable regime for
SGOR-SMC. Taken as a whole, these results indicate that the SGOR-SMC premium purchases
\emph{reliability and peak fidelity}, not raw efficiency, so its value is
conditional on how costly a residual specification violation is downstream.

\paragraph{Generator robustness.} Because every strategy repairs the \emph{same} base outputs, the generator enters the design as a controlled robustness factor rather than an axis of analysis, and Fig.~\ref{fig:model} supports two conclusions. First, the interpretation drift that SGOR is built to repair is present for all three generators (\texttt{gpt-4.1}, \texttt{llama-3.3-70B}, and \texttt{gpt-5.5}): the phenomenon is a property of instruction following under specification pressure, not an artefact of any single model or architecture. Second, the strategy ranking is stable across generators, which is why we aggregate improvements over them and make no per-generator recommendation. This robustness is consistent with our base-competence account of the cross-lingual results (\S\ref{sec:lang}): whether refinement pays off is governed chiefly by the starting quality of the output to be repaired, a quantity that varies far more with language and task than with which generator produced the draft. Per-model adaptation, such as tuning the particle budget or the enforcement weights to a specific backbone, is therefore orthogonal to our claims and left out of scope; the generator is varied only to establish that the reported effects generalise.

\begin{table}[t]
\centering
\begin{tabular}{lrrrl}
\toprule
Comparison & $n$ & Mean $\Delta$ & $d$ & Isolates \\
\midrule
SGOR-SMC vs SCR & 427 & 0.151*** & 1.05 & decomposition $+$ iteration \\
SGOR-SMC vs ICA & 433 & 0.101*** & 0.86 & particle diversity \\
SGOR-SMC vs DCI & 466 & 0.059*** & 0.42 & causal ordering \\
\bottomrule
\end{tabular}
\caption{Paired matched-item tests on shared generation IDs (SGOR-SMC minus
baseline). The decreasing effect size from SCR to DCI traces the marginal value of
each architectural ingredient.}
\label{tab:pairs}
\end{table}

\section{Discussion}

\subsection{SGOR-SMC is a specialist, not a universal solution}
\label{sec:specialist}

The results tell a more qualified story than "our method wins". SGOR-SMC does achieve the highest mean fidelity and the lowest variance, and on matched items it beats every baseline with significant effect sizes. But DCI, a far simpler
iterative rewrite, recovers nearly 90\% of the mean gain at a third of the cost and wins outright in 15 of 29 cells. The honest conclusion is that SGOR-SMC is a \emph{specialist}: its advantage is real but concentrated in identifiable
regimes: low-quality inputs (\S\ref{sec:ceiling}), multi-hop and cultural reasoning (\S\ref{sec:task}), and low/mid-resource languages, especially Portuguese (\S\ref{sec:lang}). Reporting this boundary rather than a blanket
superiority claim both strengthens the scientific case and yields actionable deployment guidance \citep{lipton2019}.

\subsection{What each architectural ingredient contributes}

Because each baseline is an exact ablation of SGOR-SMC that removes a single architectural ingredient, the pairwise contrasts operate as a controlled experiment and let us attribute SGOR-SMC's advantage to specific design choices rather than to an undifferentiated bundle of changes. Concretely, the SGOR-SMC$-$SCR gap isolates the value of decomposition and iteration, the SGOR-SMC$-$ICA gap isolates particle diversity, and the SGOR-SMC$-$DCI gap isolates causal ordering, so any observed difference can be charged to the one ingredient that distinguishes the two strategies. The matched-item effect sizes (Table~\ref{tab:pairs}) and the variance pattern (Table~\ref{tab:variance})
together imply a hierarchy. Component decomposition and iteration are the largest contributors (the SCR gap is biggest, and ICA/DCI both beat single-pass SCR). Particle filtering adds a second, distinct benefit that is best understood as
\emph{variance reduction}: it roughly halves the coefficient of variation relative to the single-path ICA, ensuring that at least one of $N=6$ correction paths succeeds even when the optimal edit is not obvious from the initial output. Causal ordering contributes a smaller but significant stability gain by performing destructive edits before additive ones, reducing interference, which is the isolated SGOR-over-DCI margin. This decomposition turns SGOR from a bundle of heuristics into an architecture whose parts have measured, separable value.

\subsection{Knowing when to refine: a quality-gated routing policy}
\label{sec:routing}

Our most important practical finding is simple: the improvement refinement yields is governed far more by an output's starting quality than by which strategy is applied to it (\S\ref{sec:ceiling}), and this reframes the question a practitioner should ask first. Across the full grid, the strongest predictor of how much a refiner improves an output is not which of the four strategies is applied but the aggregate fidelity of the output before refinement: gains are large when the input is weak, shrink toward zero as the input approaches the quality ceiling, and occasionally turn negative once little genuine repair remains. The choice of strategy is a second-order effect by comparison, so that on an already-strong output even our best refiner has little left to recover while a poorly matched one can actively degrade it. The natural instinct in this setting is to ask \emph{which refinement method is best}, but our results indicate that this is the wrong first question: because the achievable gain is largely fixed by the input, the decision with the greatest leverage over both quality and cost is \emph{whether} to refine a given output at all and, if so, \emph{how much} compute to spend on it, rather than the pursuit of a uniformly superior refiner. In short, knowing which outputs are worth repairing, and how hard, matters more than owning a marginally better repairer. Because improvement is largely predetermined by the input and because cheap strategies can \emph{harm} good
outputs, the highest-value control is a quality gate, not a better refiner. The cell-level patterns compose into a concrete routing policy (Table~\ref{tab:routing}): skip refinement when the output is already strong; use
the cheap iterative DCI in the broad middle and for logical reasoning; and reserve expensive SGOR-SMC for low-quality inputs in the task/language regimes where its exploration pays off. Applied to our distribution this routes roughly 20\% of inputs to "skip", 50\% to DCI, and 30\% to SGOR-SMC, projecting a 60--70\% cost reduction relative to always-SGOR with under 5\% expected quality loss and no increase in regression risk. We stress that this is a \emph{proposed} policy: its thresholds and projected savings are read off the same cells used to characterise the patterns above, not estimated on a held-out split, so the quoted reduction is a projection rather than a prospectively validated result. Validating the gate on held-out inputs (or learning it, \S\ref{sec:future}) is left as future work.

\begin{table}[t]
\centering
\begin{tabular}{p{0.40\linewidth}p{0.13\linewidth}p{0.37\linewidth}}
\toprule
Condition & Action & Rationale \\
\midrule
$q \ge 0.7$ & Skip refinement & Negligible expected gain; SCR/ICA risk regression \\
$0.5 \le q < 0.7$ (any task) & DCI & SGOR-SMC margin $\approx +0.023$; DCI at $\sim$1/3 cost \\
Task $=$ logical reasoning (any $q$) & DCI & Decomposition harms global coherence ($+0.08$ to $+0.27$ for DCI) \\
$q < 0.5$, task $\in$ \{multihop, cultural multihop\} & SGOR-SMC & Particle diversity finds cross-component links ($+0.05$ to $+0.32$) \\
$q < 0.5$, language $\in$ \{por, swa, arb\} & SGOR-SMC & Low/mid-resource sweet spot ($+0.03$ to $+0.14$ over DCI) \\
$q < 0.5$, otherwise & SGOR-SMC & Q1 advantage $+0.096$; lowest variance for reliability \\
\bottomrule
\end{tabular}
\caption{Cost-optimised routing policy derived from the results. $q$ denotes the original aggregate fidelity of the candidate output.}
\label{tab:routing}
\end{table}

\subsection{When to use each strategy}
\label{sec:wheneach}

The routing policy of Table~\ref{tab:routing} is input-conditioned; the complementary, practitioner-facing view is to ask which strategy each method suits best. All four have a defensible deployment niche.

\textbf{SGOR-SMC} is the choice when residual specification violations are costly and the input is hard: low starting fidelity ($q<0.5$), multi-hop or cultural reasoning, and low/mid-resource languages, with creative and reasoning generation in Portuguese, Swahili, and Arabic the clearest wins. It is also the safest \emph{uniform} default, being simultaneously highest-mean and lowest-variance (Table~\ref{tab:variance}) and non-regressing in every quality quartile
(Table~\ref{tab:quartile}).

\textbf{DCI} is the rational general-purpose default: it captures $\approx$90\% of SGOR-SMC's mean at roughly a third of the cost, stays non-negative across all quartiles, and is the \emph{preferred} strategy, not merely a cheaper
fallback, for logical reasoning and high-resource languages, where holistic iteration beats decomposition.

\textbf{ICA} is best positioned as a predictable middle ground for latency-bound, real-time systems: its single ordered pass ($N=1$) has a fixed, bounded call budget with no variable iteration or particle fan-out, so it trades some mean
fidelity for deterministic latency. Its higher variance (CV 2.19) means it should be used where worst-case \emph{time} matters more than worst-case quality, and it is most appropriate in the mid-fidelity band where a single component-wise sweep is usually sufficient.

\textbf{SCR} is the cost floor: a single rewrite ($\sim$3 calls) that recovers roughly 90\% of the achievable gain on easy, structured tasks at a fraction of the budget, making it the sensible choice for high-throughput summarization-style pipelines, provided it sits behind a quality gate, since it is the one strategy that reliably \emph{degrades} moderate-to-high-quality inputs ($-0.06$ in Q4).

These roles are the strategy-conditioned counterpart of the input-conditioned policy in Table~\ref{tab:routing}: the two views describe the same decisions from opposite directions and agree by construction, so a practitioner can enter either from the output at hand (Table~\ref{tab:routing}) or from a strategy already in the stack (this subsection). These verdicts concern refinement strategies, not generator models: the ranking holds across all three generators (Fig.~\ref{fig:model}), so we make no per-generator recommendation, having varied the generator only to confirm robustness.

Two structural findings generalise beyond our specific system. First, the Arabic penalty is uniform across strategies, which localises it to base-model capability on RTL, non-Latin, morphologically rich text rather than to any refinement method; refinement can partially compensate (SGOR-SMC retains the best absolute Arabic gain) but cannot remove an upstream ceiling. Second, the logical-reasoning result shows that component decomposition is not universally beneficial: when the quality target is a globally coherent artefact, holistic iteration (DCI) outperforms
component-wise repair. Both findings argue for treating language and task structure as first-class design factors rather than nuisance variables, echoing the cross-lingual evaluation literature \citep{conneau2020,ahuja2024} and
connecting to iterative self-correction work where holistic reflection drives gains \citep{shinn2023,chen2024}.

\subsection{Limitations and threats to validity}
\label{sec:limitations}

Several caveats bound these conclusions. \textbf{Coverage} is partial (117 of 120 cells), and some cells are thin (Portuguese SGOR-SMC has $n=90$ but German only $n=10$), so the strongest cross-lingual claims (the Portuguese "anomaly", high-resource sufficiency) warrant a fuller matrix before being treated as settled. \textbf{Measurement} is automated end-to-end: target and output specifications are extracted by an LLM and compared via embedding-based semantic Jaccard (\texttt{ada-002}, threshold 0.80). This proxy could miss failure modes that score well component-wise yet remain factually wrong, unnatural, or culturally inappropriate, and the extractors themselves may be less accurate in Arabic and Swahili, meaning part of the observed Arabic penalty could be a measurement artefact. A human-annotation study on a stratified sample (spanning strategies, quartiles, and languages) is the clearest way to validate the proxy and detect blind spots, and we regard it as essential follow-up. \textbf{Cost} figures are nominal call counts, not wall-clock or token-level costs, so the cost--benefit frontier is indicative rather than exact. \textbf{LLM-as-judge bias.} Because the extractor, assessor, and refiner in each cell share the generator's model family (Table~\ref{tab:repro}), a shared-model-family self-preference effect cannot be ruled out: an evaluator may score outputs from a related model more favourably, which the stratified human study above is also designed to probe. \textbf{Interpretability} is claimed as a \emph{design property} of the six-component schema, not an empirically validated one; we do not test whether users find the specifications interpretable, and make no user-validated interpretability claim. Finally, the component-ordering result motivates a direct \textbf{ablation of the refinement order} (e.g.\ a $T$-first schedule), which we leave to future work.

\subsection{Future work}
\label{sec:future}

Beyond the human-validation study and the order experiment described above, three further directions follow naturally from our findings. (i)~\emph{Learned routing.} The gate in Table~\ref{tab:routing} currently relies on hand-specified fidelity thresholds and task/language rules. Because starting quality is the dominant predictor of gain, a natural next step is to learn this gate directly, training a lightweight classifier or regressor to predict the expected improvement of each strategy from cheap features of the input (its estimated fidelity, task, language, and per-component gap profile) and to route accordingly, which would replace our fixed thresholds with a data-driven policy that adapts as the input distribution shifts. (ii)~\emph{Input-adaptive compute.} We fix the particle count at $N=6$ for every input, yet the ceiling analysis shows that the marginal value of exploration varies sharply with starting quality: near the ceiling extra particles are largely wasted, while on hard, low-fidelity inputs they are decisive. This calls for \emph{adaptive} rather than fixed sampling: allocating $N$ per input, driven by the effective sample size and the predicted gain, is an instance of adaptive SMC \citep{delmoral2012} in the spirit of KLD-sampling \citep{fox2003}, spending few particles where the posterior is easy and many where it is hard. Coupling this ESS-based control with a value-of-computation trigger for exploration would concentrate compute where it pays off and could recover most of the quality of a fixed large budget at a fraction of its cost. (iii)~\emph{Broader evaluation and true cost accounting.} Our conclusions rest on five languages and nominal LLM-call counts. Extending the language panel, particularly with additional low-resource and non-Latin scripts, would test how far the base-competence account of the cross-lingual results generalises, and replacing call counts with token-level and wall-clock cost measurements would turn the currently indicative cost--benefit frontier into one that can be optimised directly rather than merely described. (iv)~\emph{Prompt-level repair and fluency evaluation.} Every baseline evaluated here is an \emph{output-level} repair strategy, and fidelity is scored against the specification only. The natural next comparison is a \emph{prompt-level} repair condition, which rewrites or re-issues the source instruction rather than the output, evaluated alongside an independent human or automatic judgement of target-language fluency and naturalness; together these would test the two claims we deliberately scope out of the present study.

\section{Conclusion}

This work asked not merely whether particle-filtered refinement improves instruction following, but when, why, and at what cost. By framing output repair as Sequential Monte Carlo inference over an interpretable six-component specification and isolating each design choice through exact ablations, we attribute the measured gains to particular mechanisms rather than to the method as a whole. The resulting picture is conditional rather than absolute: SGOR-SMC delivers a genuine but bounded advantage, and our central contribution is to specify the conditions under which it holds, weakens, or reverses.

Seen this way, SGOR-SMC is best understood along four dimensions. It is a \emph{specialist}, strongest and most reliable on low-quality inputs in multi-hop and culturally grounded reasoning, where correct outputs must satisfy tightly coupled requirements. Its dominant contribution is \emph{variance reduction}: maintaining $N=6$ diverse correction paths roughly halves the coefficient of variation relative to single-path refinement, so its benefit is improved reliability at least as much as a higher mean. It is most effective for \emph{mid-resource} languages such as Portuguese, where base-model competence is high enough for diverse exploration to pay off yet not so high that a single pass suffices. And it is \emph{counterproductive for logical reasoning}, where coherence is a global property that component-wise decomposition fragments and the holistic DCI baseline prevails in every language shown.

The most consequential result, however, concerns the baselines rather than the proposed method. A plain diagnose-then-correct loop, DCI, with neither particle filtering nor causal ordering, recovers close to 90\% of SGOR-SMC's mean gain at roughly a third of the cost and wins outright in 15 of 29 head-to-head cells. Reporting this boundary honestly is a strength rather than a concession: it delimits where the additional machinery pays off and converts the evaluation into concrete guidance. In practice the governing variable is the starting quality of the output, not the choice of refiner, which motivates a quality-gated policy that skips already-strong outputs, defaults to the cheaper DCI in the broad middle, and reserves SGOR-SMC for the low-fidelity, high-coupling regimes in which its exploration earns its cost.

\bibliography{tmlr}
\bibliographystyle{tmlr}

\newpage

\appendix

\section{Additional Methodology Details}
\label{app:methods}

This appendix collects the more technical components of the methodology (Section~\ref{sec:method}) that are not required to follow the main argument: the sub-type taxonomies for the open-ended specification components, the formal effective-sample-size result, the refinement-kernel prompts with a worked trace, and the full variance-reduction treatment.

\subsection{Output-structure and pragmatic sub-type taxonomies}
\label{app:taxonomies}

The two open-ended components, $O$ and $P$, are given explicit sub-type taxonomies (Tables~\ref{tab:O_taxonomy} and~\ref{tab:P_taxonomy}). These tell the extractor what kinds of requirement to look for and let the assessor route each requirement to an appropriate check.

\begin{table}[ht!]
\centering
\small
\begin{tabular}{lll}
\toprule
Sub-type & Description & Example \\
\midrule
Sequencing      & Order of content elements        & "Present arguments weakest to strongest" \\
Hierarchy       & Hierarchical organisation        & "Use main headings with sub-points" \\
Flow            & How sections connect             & "Each paragraph builds on the previous" \\
Composition     & How elements combine             & "Interleave evidence with analysis" \\
Framing         & Opening/closing structure        & "Begin with a hook, end with a CTA" \\
Proportionality & Relative emphasis across sections & "Equal space on each argument" \\
\bottomrule
\end{tabular}
\caption{Taxonomy of output-structure ($O$) sub-components.}
\label{tab:O_taxonomy}
\end{table}

\begin{table}[ht!]
\centering
\small
\begin{tabular}{lll}
\toprule
Sub-type & Description & Example \\
\midrule
Audience      & Target reader characteristics        & "For medical professionals" \\
Register      & Formality level                      & "Use formal academic register" \\
Cultural      & Culture-specific conventions         & "Japanese business-letter conventions" \\
Tone/Voice    & Emotional colouring, authorial stance & "Empathetic but not patronising" \\
Implicit      & Unstated but inferable requirements  & Context-dependent assumptions \\
Accessibility & Cognitive/linguistic accessibility   & "Avoid jargon; simple sentences" \\
\bottomrule
\end{tabular}
\caption{Taxonomy of pragmatic-requirement ($P$) sub-components.}
\label{tab:P_taxonomy}
\end{table}

\subsection{Monotonic effective-sample-size degradation}
\label{app:ess}

The following formalises the instability of single-shot enforcement noted in Section~\ref{sec:target-method}.

\begin{proposition}[Monotonic ESS degradation]
\label{prop:ess}
Let $\pi_m(o)\propto\pLLM(o)\exp(-\lambda\sum_{j=1}^{m}G_j(\Sp,o))$ be the target after enforcing the first $m$ components in the order $F\!\to\!C\!\to\!O\!\to\!R\!\to\! P\!\to\!T$. With $q=\pLLM$, $\ESS(\pi_{m+1},q)\le\ESS(\pi_m,q)$ for $m=1,\dots,5$, with equality iff $G_{m+1}(\Sp,o_n)=0$ for every particle.
\end{proposition}

\noindent\emph{Proof sketch.} The weight under $\pi_{m+1}$ is $w_n^{(m+1)}= w_n^{(m)}\exp(-\lambda G_{m+1}(\Sp,o_n))$. Since $G_{m+1}(\Sp,o)\ge 0$, the extra factor only widens the relative separation between particles that satisfy the new dimension and those that do not, increasing $\sum_n W_n^2$ and hence lowering $\ESS$.\hfill$\square$

\subsection{Refinement kernels and a worked trace}
\label{app:kernels}

\paragraph{Initialisation, mutation, and selection.} The sampler is seeded by asking
the generator for $N$ diverse variants of the input draft (line~2), giving the filter
multiple starting points rather than committing to one. At each stage the kernel
$\mathcal{R}_k$ is a \emph{constrained} rewrite: it conditions on the current draft
and the stage-$k$ gap $\Delta S_k$ and is explicitly forbidden from disturbing
already-satisfied components. Two stages use specialised prompts. The structure
kernel ($k=3$) is content-preserving:
\begin{quote}\itshape
"Reorganise the output to satisfy [$\Delta O$] while preserving all content. Do not
add, remove, or alter the substantive content, only restructure."
\end{quote}
and the pragmatic kernel ($k=5$) is surface-level:
\begin{quote}\itshape
"Revise the output for [$\Delta P$]. Adjust vocabulary, phrasing, and register as
needed. Do not alter content, structure, or previously satisfied components."
\end{quote}
On the running example, stage~1 ($F$) deletes the pricing sentence; stage~2 ($C$)
trims the draft to $\approx$150 German words and merges paragraphs toward the
three-paragraph target; stage~3 ($O$) enforces exactly three paragraphs with the CTA
framed last; stages~4--5 confirm the required CTA and the formal register; and
stage~6 ($T$) verifies the result still reads as a product announcement. After the
final stage the algorithm returns the single highest-scoring particle (the maximum
\emph{a posteriori}, or MAP, estimate) rather than a posterior average, because the
deliverable is one output, not a distribution.

\subsection{Variance reduction}
\label{app:vr}

Three properties make the six-stage sampler intrinsically noisy: a vast discrete
output space, stochastic LLM-based scoring, and tiny particle budgets. The noise is,
moreover, unequal across components: structural and pragmatic judgements are the
most ambiguous, with assessment-noise variances ordered
$\sigma_{\mathrm{prag}}^2\ge\sigma_{\mathrm{struc}}^2\ge\sigma_{\mathrm{judge}}^2$.
Because the cumulative estimator variance accumulates the per-stage terms plus their
cross-covariances,
$\mathrm{Var}[\hat I]=\sum_{j}\mathrm{Var}_j+2\sum_{i<j}\mathrm{Cov}_{ij}$, the
$O$ and $P$ stages can dominate, so SGOR-SMC layers six complementary
variance-reduction techniques (Table~\ref{tab:vr}).

\emph{Rao-Blackwellisation.} The specification partitions as
$\Sp=\Sdet\cup\Sstoch$, and the compliance score splits into an exact,
zero-variance part and an estimated part,
\begin{equation}
\phi(o)=\underbrace{\phi_{\mathrm{det}}(o)}_{\mathrm{Var}=0}
       +\underbrace{\hat\phi_{\mathrm{stoch}}(o)}_{\text{estimated}},
\qquad
\phi_{\mathrm{det}}(o)=\frac{1}{|\Sdet|}\sum_{s_i\in\Sdet}v_i(o),
\label{eq:rb}
\end{equation}
so that $\mathrm{Var}[\phi_{\mathrm{det}}+\hat\phi_{\mathrm{stoch}}]\le
\mathrm{Var}[\hat\phi]$ by the Rao--Blackwell theorem, with equality only when
$\Sdet=\emptyset$. Migrating deterministically checkable $O$/$P$ properties into
$\Sdet$ enlarges the zero-variance partition and also saves judge calls.

\emph{Adaptive tempering.} Each per-stage inverse temperature is set to the largest
value that keeps the sampler healthy, $\beta_k^{*}=\max\{\beta>0:\ESS(\beta)\ge
N/2\}$, which prevents the sharp target shifts that the structure and pragmatics
stages would otherwise induce.

\emph{Systematic resampling} replaces multinomial resampling, lowering selection
variance ($\mathrm{Var}_{\mathrm{sys}}[N_n]\le\mathrm{Var}_{\mathrm{mult}}[N_n]$),
and \emph{gap-informed proposals} restrict each mutation kernel $\mathcal{R}_k$ to
content-preserving edits targeted at $\Delta S_k$ (e.g.\ template-guided
restructuring at $k=3$, register/tone adjustment at $k=5$), keeping mutation
mass aligned with the current objective rather than triggering free-form rewrites.

\emph{Multi-judge consensus} averages $M_P$ independent assessments of the noisy
pragmatic score, reducing its variance to $\sigma_{\mathrm{prag}}^2/M_P$ (so
$M_P=3$ brings it close to $\sigma_{\mathrm{judge}}^2$). \emph{Hierarchical
structure scoring} decomposes $G_O$ into macro/meso/micro levels and evaluates the
deterministic share $\rho$ exactly, giving
$\mathrm{Var}[\hat G_O^{\mathrm{hier}}]=(1-\rho)^2\sigma_{\mathrm{struc}}^2$, a
$36$--$64\%$ reduction at the empirically typical $\rho\approx 0.4$--$0.6$. The three
levels are macro-structure (section count, intro/conclusion presence; deterministic),
meso-structure (section ordering, paragraph grouping; partly deterministic), and
micro-structure (sentence-level coherence, transition quality; stochastic), and only
the last is left to the noisy judge.

A complementary device is the \emph{pragmatic anchor}: a deterministically detectable
textual feature that proxies a stochastic pragmatic requirement
(Table~\ref{tab:anchors}). Computing anchor compliance before invoking the assessor
lets the sampler reject obviously non-compliant particles (e.g.\ a draft full of
contractions cannot satisfy a formal-register requirement) without spending a judge
call, which both saves budget and removes a noisy evaluation from the variance sum.

\begin{table}[t]
\centering
\small
\begin{tabular}{lll}
\toprule
Pragmatic requirement & Anchor & Detection method \\
\midrule
Formal register   & Absence of contractions, slang & Regex matching \\
Child audience     & Flesch--Kincaid grade $\le 6$  & Readability formula \\
Academic audience  & Citation patterns, hedging     & Pattern detection \\
Empathetic tone    & First/second-person pronouns   & Lexicon matching \\
\bottomrule
\end{tabular}
\caption{Examples of pragmatic anchors: cheap deterministic proxies for otherwise
stochastic pragmatic requirements.}
\label{tab:anchors}
\end{table}

\begin{table}[t]
\centering
\small
\begin{tabular}{lll}
\toprule
Technique & Variance source addressed & Stages \\
\midrule
Rao-Blackwellisation         & Stochastic scoring of deterministic components & All \\
Adaptive tempering           & Mismatch between successive targets            & All \\
Systematic resampling        & Randomness in particle selection               & Triggered \\
Gap-informed proposals       & Proposal--target mismatch (free-form rewriting) & All \\
Multi-judge consensus        & Pragmatic-assessment subjectivity ($\sigma_{\mathrm{prag}}^2$) & $k=5$ \\
Hierarchical structure score & Structural-assessment ambiguity ($\sigma_{\mathrm{struc}}^2$) & $k=3$ \\
\bottomrule
\end{tabular}
\caption{The six variance-reduction techniques in SGOR-SMC and the uncertainty
source each targets.}
\label{tab:vr}
\end{table}

\section{Supplementary Diagnostic Figures}
\label{app:suppfigs}

The main text is deliberately economical in its use of figures, reproducing only those plots that carry the central argument: the overall strategy comparison (Figure~\ref{fig:strategy}), the cross-lingual and task summaries
(Figures~\ref{fig:lang} and~\ref{fig:task}), the component radar and drift heatmap (Figures~\ref{fig:radar} and~\ref{fig:drift}), the cost, convergence and model-robustness panels (Figures~\ref{fig:cost}--\ref{fig:model}), and a single per-language "spotlight" for Portuguese (Figure~\ref{fig:spotlight}), the regime in which SGOR-SMC's margin is widest. Our analysis pipeline, however, emits a larger family of diagnostic plots than can be accommodated in the body without diluting that argument. For completeness and reproducibility we collect the remaining figures here and explain what each adds to, rather than merely duplicates, the main results. Every plot is regenerated from the same
$4{,}532$-output result set and the per-cell statistics in \texttt{table\_supp1\_extended\_results.csv}; none introduces data not already summarised in Section~\ref{sec:overall}--Section~\ref{sec:comp}.

\subsection{End-to-end system architecture}
\label{app:overview}

\begin{figure}[p]
\centering
\includegraphics[width=\linewidth]{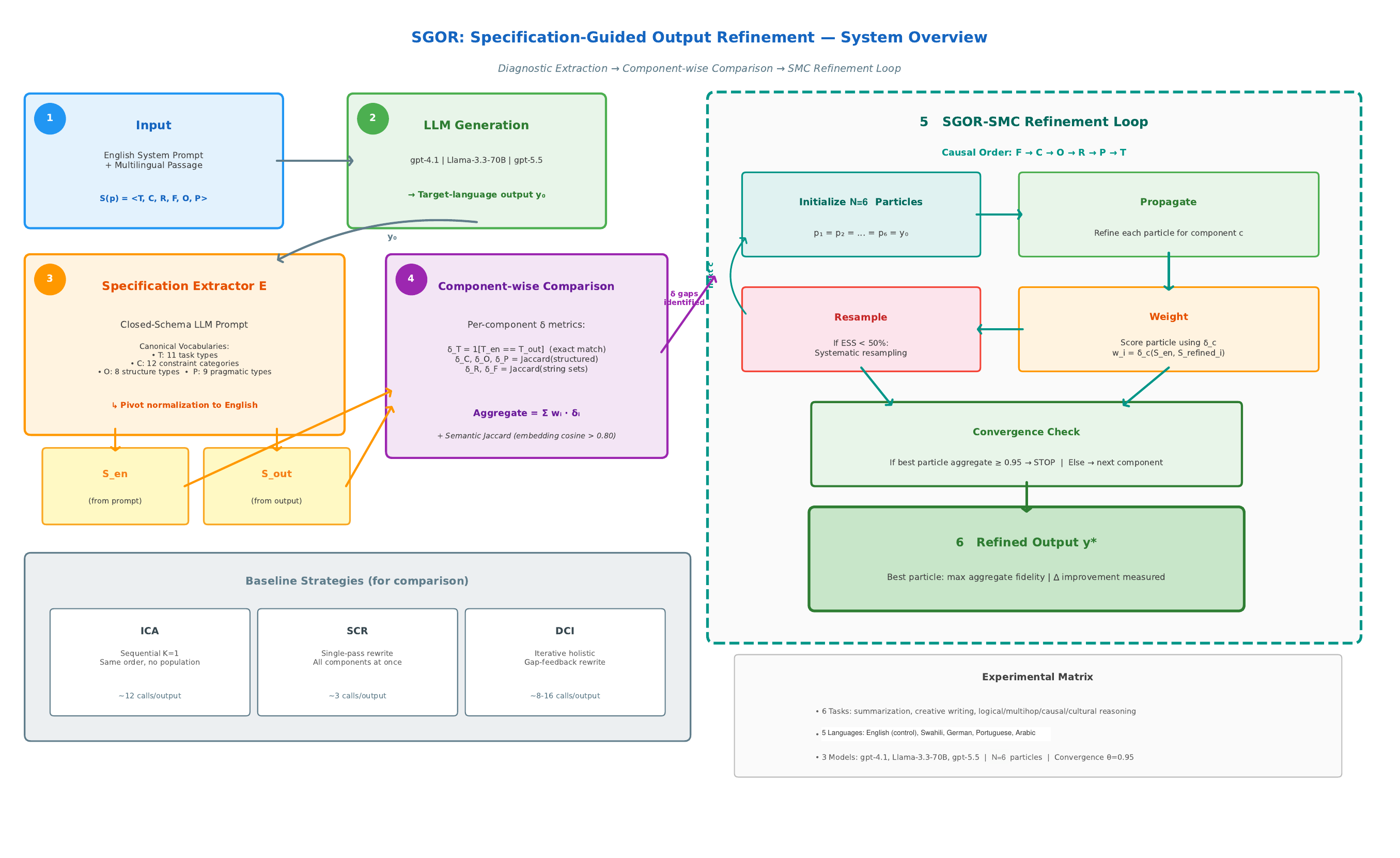}
\caption{End-to-end SGOR system overview: diagnostic extraction $\to$ component-wise comparison $\to$ SMC refinement loop, with the three ablationbaselines and the experimental matrix ($6$ tasks $\times$ $5$ languages $\times$
$3$ models, $N=6$ particles, $\theta=0.95$). Expository companion to Section~\ref{sec:method}.}
\label{fig:overview}
\end{figure}

Figure~\ref{fig:overview} is the schematic counterpart to the formal development in Section~\ref{sec:method}. It traces a single instruction from the English system prompt and multilingual passage (left) through LLM generation, closed-schema specification extraction $E$ with pivot normalisation to English, and per-component $\delta$ comparison, into the particle-filtered refinement loop (right): $N=6$ particles initialised at $y_0$, propagated component-by-component in the fixed causal order $F\!\to\!C\!\to\!O\!\to\!R\!\to\!P\!\to\!T$, reweighted by the per-component gap $\delta_c$, systematically resampled when $\ESS<50\%$, and terminated once the best particle's aggregate fidelity reaches the convergence threshold $\theta=0.95$. The lower-left inset situates the three ablation baselines (ICA, SCR, DCI) and their approximate call budgets against this loop, making explicit which architectural ingredient each baseline removes: a visual restatement of the ablation logic quantified in Section~\ref{sec:cost} and
Table~\ref{tab:pairs}. We keep this diagram in the appendix because it is expository rather than evidential, but it is the most useful single entry point for readers reproducing the method. A vector (PDF) version is shipped alongside
the rendered raster in the \texttt{figures/} directory.

\subsection{Per-component improvement by task and language}
\label{app:compheat}

\begin{figure}[p]
\centering
\includegraphics[width=1\linewidth]{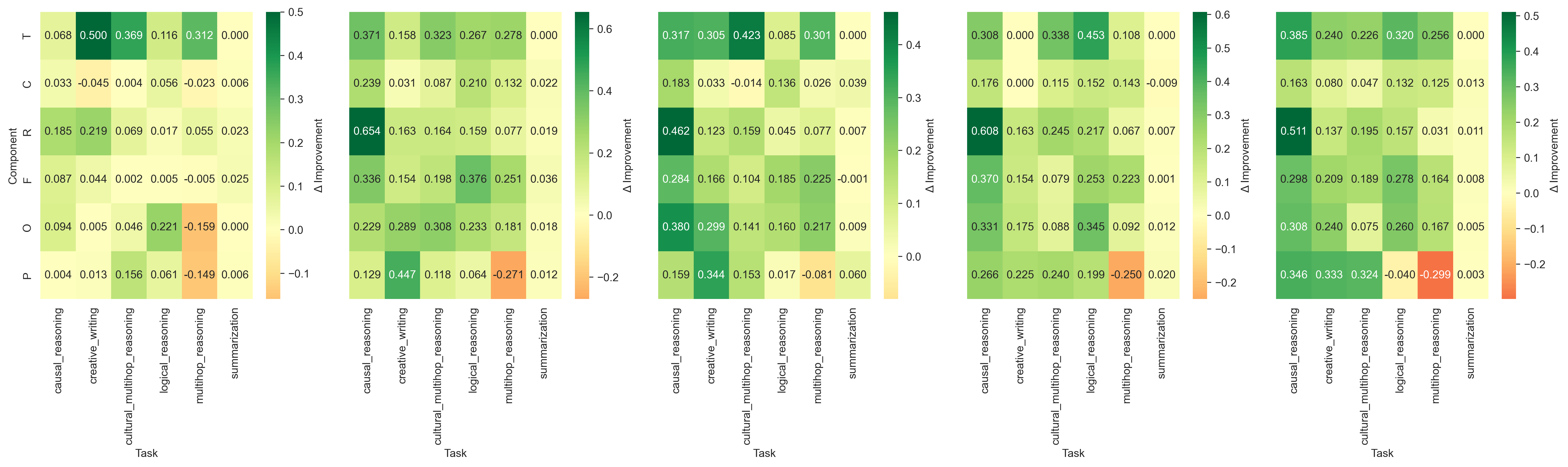}
\caption{Per-component SGOR improvement ($\Delta$ fidelity) for components $T,C,R,F,O,P$ across the six tasks, shown separately for each language. Green denotes improvement, orange degradation. The negative $P$/$O$ cells on multi-hop
reasoning visualise the cost of joint enforcement (Section~\ref{sec:target-method}); the strong $R$ column on causal reasoning and the uniform summarization band (ceiling effect, Section~\ref{sec:ceiling}) are discussed in Appendix~\ref{app:compheat}.}
\label{fig:compheat}
\end{figure}

The component radar (Figure~\ref{fig:radar}) and drift heatmap (Figure~\ref{fig:drift}) in the body aggregate over languages. Figure~\ref{fig:compheat} disaggregates the same six-component signal into a $6\times6$ grid (components
$T,C,R,F,O,P$ against the six tasks) \emph{for each of the five languages}, exposing structure that the aggregate plots average away. Three patterns are worth highlighting because they sharpen claims made in Section~\ref{sec:comp}. First, the task-type indicator $T$ is the component most reliably recovered on generative and multi-hop tasks (e.g.\ $\delta_T\!=\!0.50$ for Arabic creative writing and $\delta_T\!=\!0.80$ for Arabic multi-hop reasoning), consistent with $T$ being an exact-match component that refinement either fixes outright or not at all. Second, required-element recovery $R$ dominates on causal reasoning across \emph{every} language (German $0.654$, Portuguese $0.608$, Swahili $0.511$, English $0.462$), identifying "missing required content" as the single largest repairable gap for
that task family. Third, and most diagnostically valuable, the pragmatic component $P$ and output-structure component $O$ \emph{degrade} on multi-hop reasoning in several languages ($\delta_P$ of $-0.27$ for German, $-0.30$ for
Swahili, $-0.25$ for Portuguese; $\delta_O\!=\!-0.16$ for Arabic). This is a direct visual instance of the cost of joint enforcement formalised in Section~\ref{sec:target-method}: pushing a hard reasoning chain toward task and
required-element fidelity can trade away pragmatic and structural fidelity. The
near-uniform pale band for summarization restates the ceiling effect of
Section~\ref{sec:ceiling} at the component level: there is little headroom for any
component to improve when the starting output is already near-faithful.

\subsection{Per-language diagnostic spotlights}
\label{app:spotlights}

\begin{figure}[p]
\centering
\includegraphics[width=0.8\linewidth]{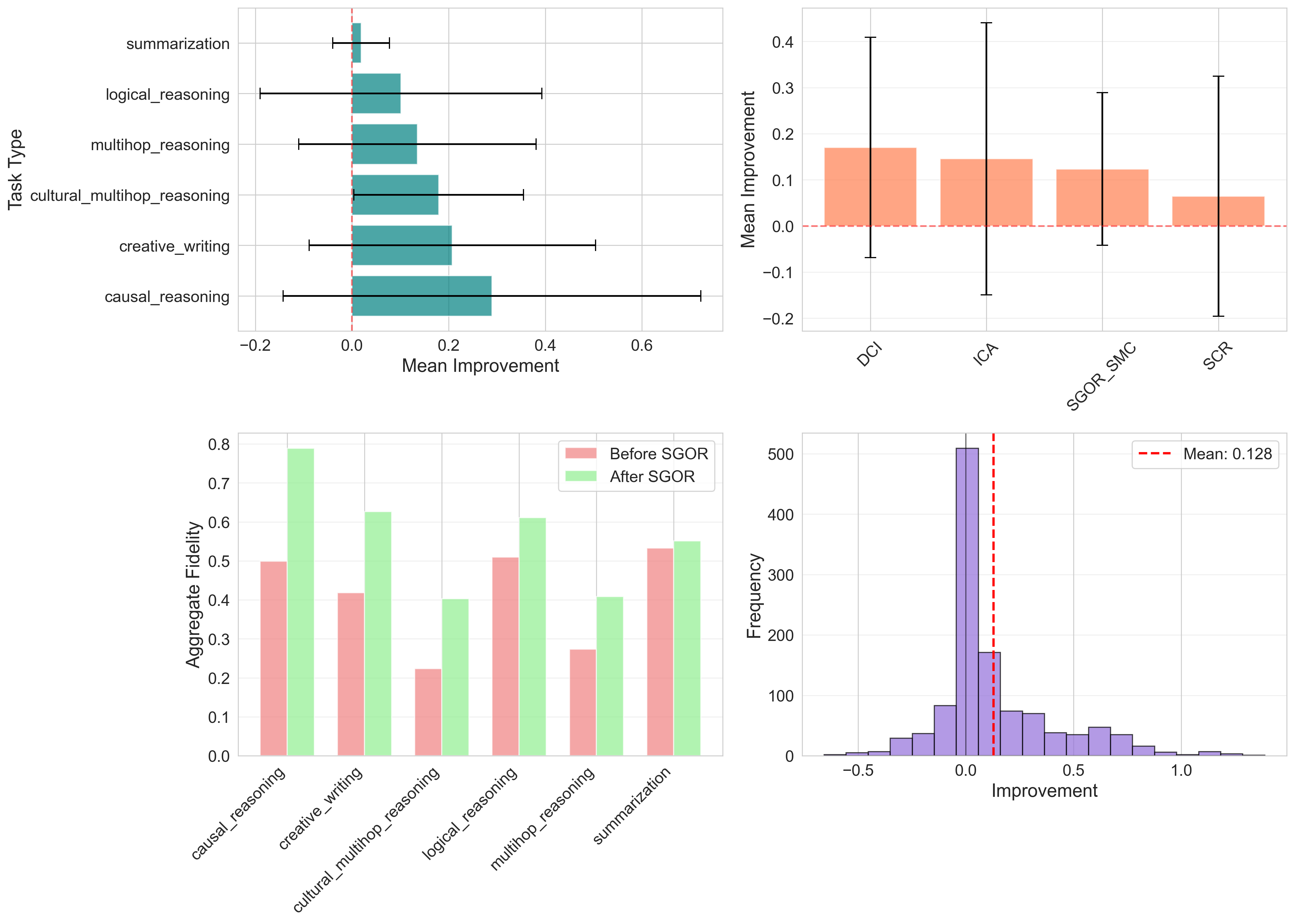}
\caption{English (control, \texttt{eng\_Latn}) spotlight. The strategy-comparison panel shows DCI, ICA and SGOR-SMC closely matched, illustrating that SGOR-SMC's advantage is not realised in the highest-resource regime (Appendix~\ref{app:spotlights}).}
\label{fig:spot_eng}
\end{figure}

\begin{figure}[p]
\centering
\includegraphics[width=0.8\linewidth]{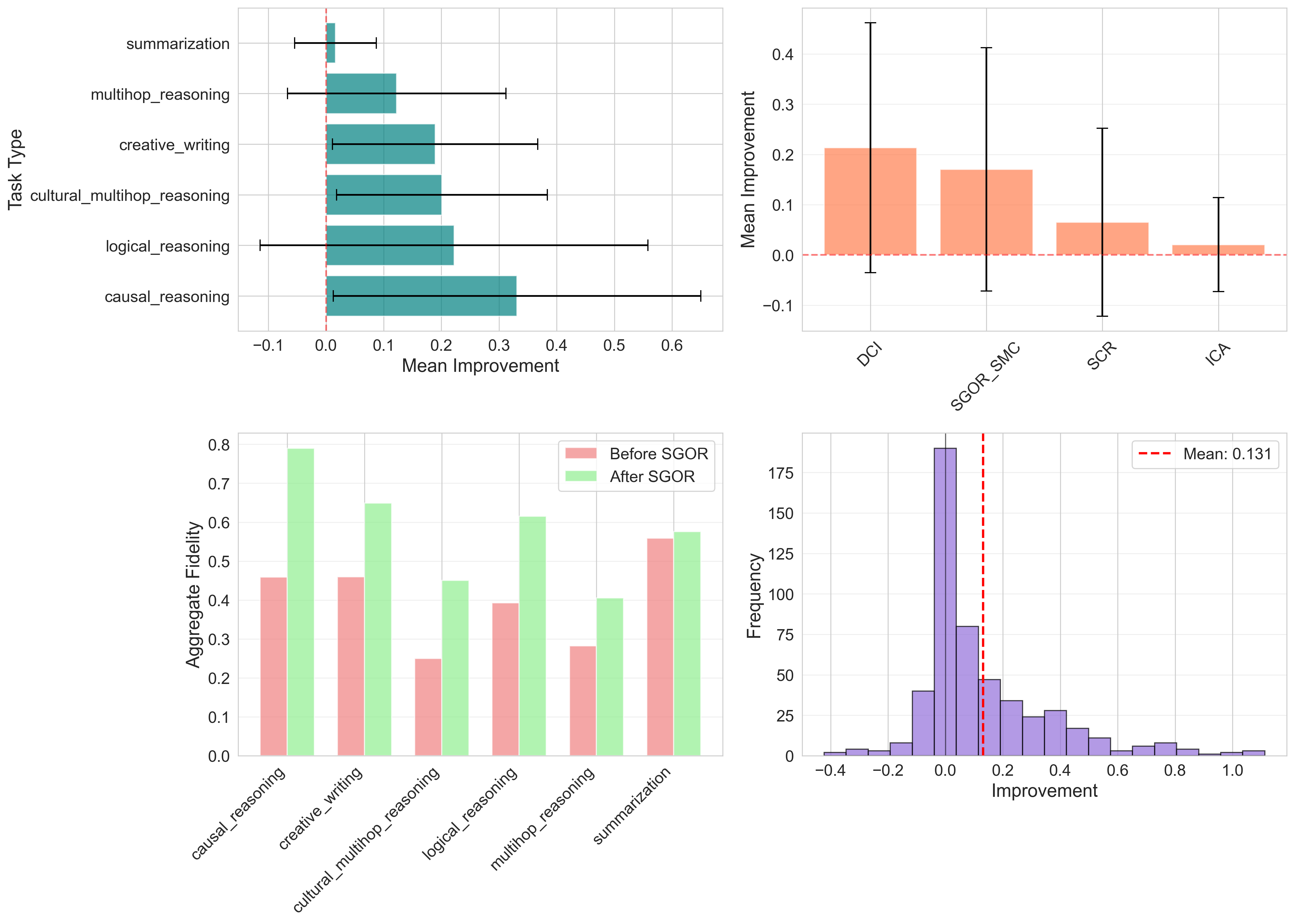}
\caption{German (high-resource Latin, \texttt{deu\_Latn}) spotlight. The holistic DCI baseline narrowly leads SGOR-SMC here, consistent with the resource-tier trend in Table~\ref{tab:resource}.}
\label{fig:spot_deu}
\end{figure}

\begin{figure}[p]
\centering
\includegraphics[width=0.8\linewidth]{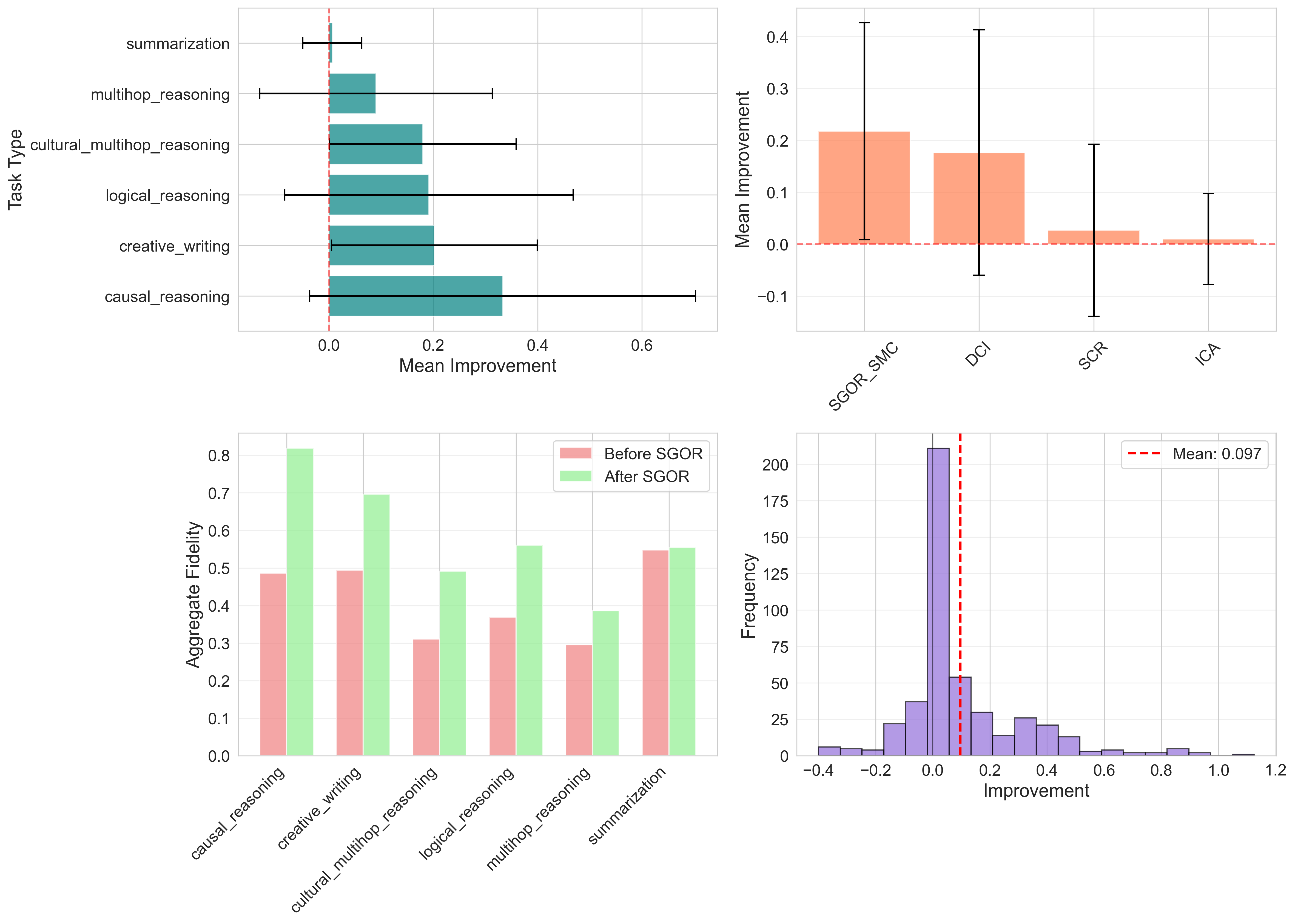}
\caption{Swahili (low-resource Latin, \texttt{swa\_Latn}) spotlight. SGOR-SMC is the clear strategy leader, marking the lower-resource regime where particle-filtered refinement begins to pay off.}
\label{fig:spot_swa}
\end{figure}

\begin{figure}[p]
\centering
\includegraphics[width=0.8\linewidth]{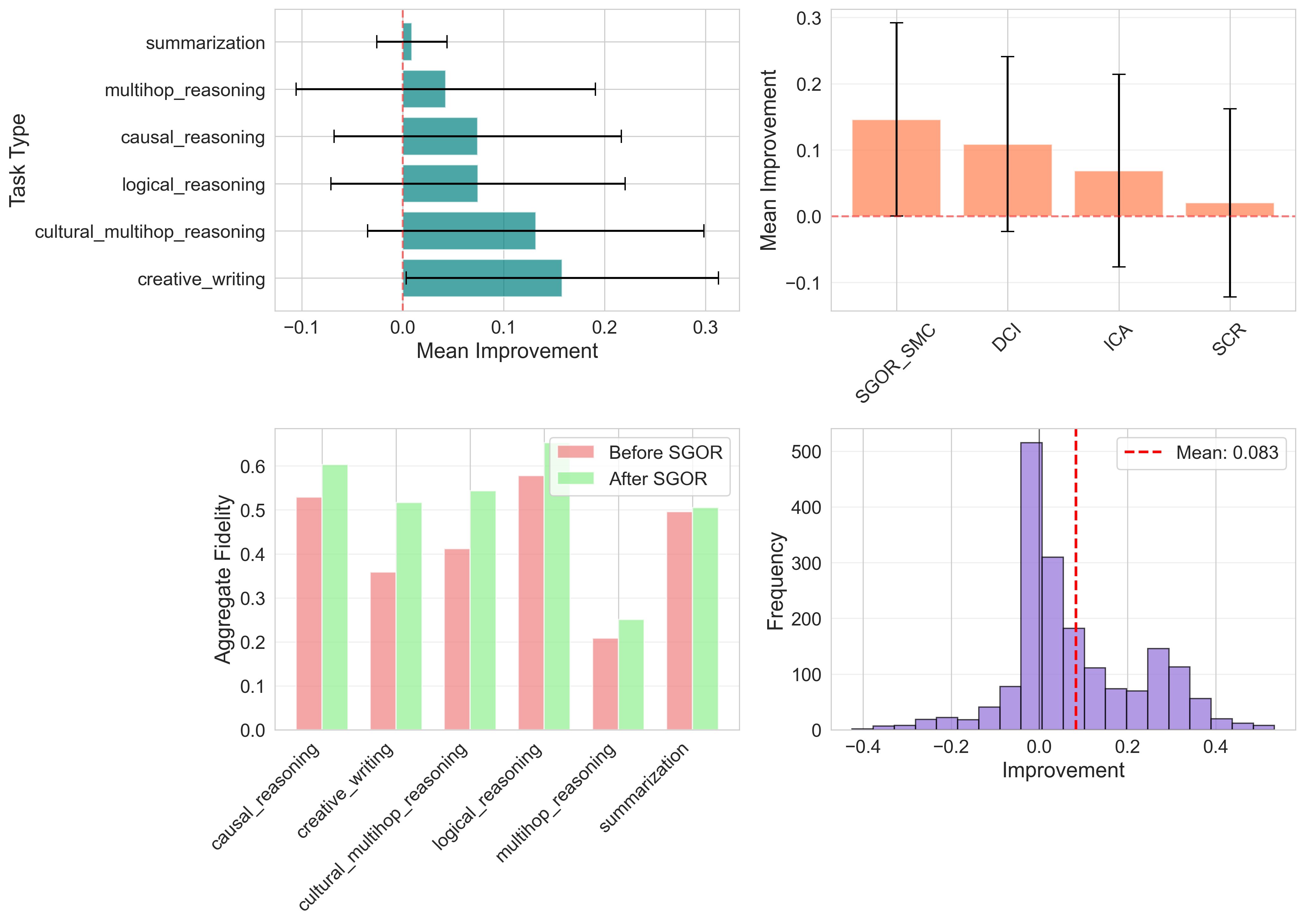}
\caption{Arabic (non-Latin, right-to-left, \texttt{arb\_Arab}) spotlight. The hardest regime overall (lowest mean improvement); SGOR-SMC leads, and creative writing rather than causal reasoning is the most-improved task.}
\label{fig:spot_arb}
\end{figure}

For Portuguese, Figure~\ref{fig:spotlight} in the body shows a four-panel "spotlight": mean improvement by task, strategy comparison with error bars, before/after aggregate fidelity, and the improvement distribution. Figures~\ref{fig:spot_eng}--\ref{fig:spot_arb} provide the matching panels for the remaining four languages, completing the per-language picture that Table~\ref{tab:lang} and Figure~\ref{fig:lang} only summarise. Read together, the strategy-comparison panels tell the cross-lingual story that motivates the specialist framing of Section~\ref{sec:specialist} and the quality-gated routing policy of Section~\ref{sec:routing} more directly than any aggregate plot. In the two highest-resource regimes the cheaper holistic baseline is competitive with or ahead of SGOR-SMC: for the English control (Figure~\ref{fig:spot_eng}; mean $\Delta=0.128$) DCI, ICA and SGOR-SMC are statistically entangled, and for German (Figure~\ref{fig:spot_deu}; mean $\Delta=0.131$) DCI edges ahead. SGOR-SMC only
becomes the clear leader as the regime gets harder, with Swahili (Figure~\ref{fig:spot_swa}; mean $\Delta=0.097$) and Arabic (Figure~\ref{fig:spot_arb}; mean $\Delta=0.083$, the lowest of any language) the clearest cases, which is exactly the niche-concentration the routing policy exploits. The Arabic panel additionally shows a task profile unlike the others: creative writing, not causal reasoning, is its most-improved task, reflecting the formatting and right-to-left/script pressures peculiar to a non-Latin language. (The Arabic spotlight is emitted under two filenames,
\texttt{fig\_lang\_arb\_Arab\_spotlight.png} and\texttt{fig\_supp4\_arabic\_spotlight.png}; they are identical, and we reproduce it
once.)

\section{Baseline Refinement Strategies: Design and Motivation}
\label{app:baselines}

To rigorously validate the SGOR-SMC framework, we compare it against three baselines, each designed to isolate a specific architectural decision. Together they constitute a controlled comparison that isolates each of SGOR-SMC's key innovations. This appendix expands the compact definitions of Section~\ref{sec:strategies-method}, giving the design rationale for each strategy. All four strategies share the extraction--assessment--gap front-end and differ only in the refinement kernel $\mathcal{R}$, so the three baselines act as exact ablations of SGOR-SMC.

\subsection{SGOR-SMC: Sequential Monte Carlo refinement (ours)} 
SGOR-SMC is our novel contribution. It models the refinement of an LLM output as a sequential state-space problem, in which the state is the current output and the observations are per-component specification-compliance scores. At each step in the causal ordering $F\!\to\!C\!\to\!O\!\to\!R\!\to\!P\!\to\!T$, the system maintains $N=6$ particles, each representing an independently refined version of the output. Particles are weighted by their specification compliance, resampled to concentrate computation on promising paths, and propagated to the next component.

This approach is \emph{inspired by} SMC rather than a literal instance of it: the usual asymptotic guarantees (as $N\to\infty$, the particle approximation converges to the true posterior) hold only under assumptions the LLM setting does not meet, namely exact likelihoods and unbiased mutation kernels, so we make no claim to posterior consistency here. We instead treat SGOR-SMC as SMC-inspired approximate inference, and the delivered output is a MAP-style highest-scoring particle, not a sample drawn from the target posterior. With $N=6$ we obtain a practical balance
between exploration, which maintains diverse correction strategies, and exploitation, which concentrates resources on high-quality paths. The causal ordering prioritises destructive edits, such as removing forbidden content, before additive ones, such as adding required elements, thereby reducing inter-component interference. The approximate cost is $\sim$36 LLM calls per output ($N=6$ particles $\times$ $K=6$ components).

\subsection{ICA: iterative compliance alignment}
ICA serves as the primary controlled baseline for evaluating particle filtering. It preserves SGOR-SMC's component decomposition and causal ordering but collapses the particle population to $N=1$, giving a single refinement path through the same six-component sequence. Comparing SGOR-SMC to ICA therefore isolates the specific contribution of particle diversity. If the two perform equivalently, particle filtering adds cost without value; if SGOR-SMC outperforms ICA, the diversity provided by multiple particles is empirically necessary for optimal refinement.
This design follows standard controlled-comparison methodology in machine learning \citep{lipton2019}. The approximate cost is $\sim$12 LLM calls per output ($N=1$ over the six components, plus overhead).

\subsection{SCR: specification-conditioned refinement}
SCR represents the simplest possible refinement baseline. Given the original output and the full specification, it asks the model to produce a corrected version in a single pass. This mirrors the approach commonly used in practice, in which the model is told what was wrong and asked to fix everything at once, and it serves as the cost floor against which the other strategies are measured. SCR removes both particle diversity and component decomposition, so comparing SGOR-SMC to SCR quantifies the combined value of SGOR's architectural innovations. SCR is analogous
to the single-pass self-refine approach \citep{madaan2023}, adapted to a specification-guided setting. The approximate cost is $\sim$3 LLM calls per output (specification extraction, a single rewrite, and verification).

\subsection{DCI: direct compliance injection}
DCI takes a holistic iterative approach. In each round it diagnoses the remaining gaps between the output and the full specification, without component decomposition, and then applies targeted corrections. This cycle repeats until convergence or a maximum iteration count. Unlike SGOR-SMC, DCI neither decomposes the specification into components nor maintains multiple refinement paths, so it removes component
decomposition while preserving iterative refinement. It is most closely related to iterative refinement approaches in which models reflect on their outputs and self-correct over several rounds \citep{chen2024,shinn2023}. Comparing SGOR-SMC to DCI isolates whether decomposition into six causal components provides value beyond simple iterative repair. The approximate cost is $\sim$8--16 LLM calls per output, varying with convergence.

\subsection{Comparison summary}
Table~\ref{tab:baseline-summary} summarises the four strategies along the three architectural axes that distinguish them, together with the role each plays in the ablation.

\begin{table}[h]
\centering
\caption{Architectural comparison of SGOR-SMC and its three ablation baselines. Each baseline removes one ingredient of SGOR-SMC, isolating its empirical contribution.}
\label{tab:baseline-summary}
\begin{tabular}{lcccl}
\toprule
Strategy & Particle filtering & Component decomposition & Iterative & Role \\
\midrule
SGOR-SMC (ours) & \checkmark\ ($N=6$) & \checkmark\ (6 components) & \checkmark\ (per-component) & Novel (this work) \\
ICA             & $\times$\ ($N=1$)   & \checkmark\ (6 components) & \checkmark\ (per-component) & Ablation of particles \\
DCI             & $\times$            & $\times$\ (holistic)      & \checkmark\ (multi-round)   & Ablation of decomposition \\
SCR             & $\times$            & $\times$\ (holistic)      & $\times$\ (single pass)     & Cost floor baseline \\
\bottomrule
\end{tabular}
\end{table}

\end{document}